%% file: main.tex
\documentclass[11pt]{article}

\usepackage[preprint]{acl}

\usepackage{times}
\usepackage[T1]{fontenc}
\usepackage[utf8]{inputenc}
\usepackage{CJKutf8}
\newcommand{\zh}[1]{\begin{CJK}{UTF8}{bsmi}#1\end{CJK}}

\usepackage{latexsym}
\usepackage{microtype}
\usepackage{graphicx}
\usepackage{booktabs}
\usepackage{multirow}
\usepackage{amsmath}
\usepackage{amssymb}
\usepackage{xcolor}

\newif\ifdraft
\draftfalse
\ifdraft
  \newcommand{\shu}[1]{{\color{red}[\textbf{Paleography:} #1]}}
  \newcommand{\todo}[1]{{\color{blue}[\textbf{TODO:} #1]}}
\else
  \newcommand{\shu}[1]{\errmessage{Unresolved paleography note}}
  \newcommand{\todo}[1]{\errmessage{Unresolved TODO}}
\fi

\newcommand{\defval}[2]{\expandafter\def\csname val@#1\endcsname{#2}}
\newcommand{\val}[1]{\ifcsname val@#1\endcsname\csname val@#1\endcsname\else{\color{red}\textbf{??\detokenize{#1}}}\fi}
\input{generated/numbers}

\title{Does Glyph Form Date Chinese Bronze Inscriptions?\\Controlling for Lexicon and Medium}

\author{Yuhan Shu \\
  Wuhan University \And
  Lifeng Han \\
  Leiden University \And
  Ziyi Li \\
  University of Sydney \AND
  Xiaohu Du \\
  Ant Group \And
  Yinqi Liu \\
  Beijing University of Technology}

\begin{document}
\maketitle

\input{sections/abstract}
\input{sections/intro}
\input{sections/related}
\input{sections/data}
\input{sections/method}
\input{sections/rq1_dating}
\input{sections/rq2_drift}
\input{sections/conclusion}
\input{sections/limitations}
\input{sections/ethics}

\bibliography{refs}

\appendix
\input{sections/appendix}

\end{document}

%% file: generated/numbers.tex
\defval{aspect/ZG-L/hw}{1.17}
\defval{aspect/cqlzge-vs-wz/hi}{13.7}
\defval{aspect/cqlzge-vs-wz/lo}{5.1}
\defval{aspect/cqlzge-vs-wz/pct}{9.0}
\defval{aspect/cqlzge/hw}{1.35}
\defval{aspect/wz/hw}{1.24}
\defval{aspect_cc/cqlzge-vs-wz/hi}{5.9}
\defval{aspect_cc/cqlzge-vs-wz/lo}{0.5}
\defval{aspect_cc/cqlzge-vs-wz/pct}{3.1}
\defval{clip-dark/lag/1/ed}{0.018}
\defval{clip-dark/lag/3/ed}{0.076}
\defval{clip/adj/WZL-CQE/ed}{0.013}
\defval{clip/lag/1/ed}{0.012}
\defval{clip/lag/2/ed}{0.042}
\defval{clip/lag/5/ed}{0.050}
\defval{data/cap/Shang}{82.3}
\defval{data/cap/ZG-L}{17.1}
\defval{data/cap/chars}{472}
\defval{data/cap/sorted}{433}
\defval{data/chars}{1,874}
\defval{data/complete/chars}{1,402}
\defval{data/glyphs}{18,448}
\defval{data/groups}{3,245}
\defval{data/groups/largest}{44}
\defval{data/groups/multi}{518}
\defval{data/groups/multi_names}{1,487}
\defval{data/interval}{1,724}
\defval{data/interval_pct}{9.3}
\defval{data/light/Shang}{45.3}
\defval{data/light/WZ-M}{13.5}
\defval{data/light/pct}{27.9}
\defval{data/names}{4,214}
\defval{data/rawperiods}{27}
\defval{data/region/glyphs}{1,610}
\defval{data/region/pct}{8.7}
\defval{data/test/glyphs}{3,262}
\defval{data/test/median_glyphs}{2}
\defval{data/test/unseen_chars}{106}
\defval{data/test/vessel_pct}{18.0}
\defval{data/test/vessels}{770}
\defval{data/test/vessels_exact}{756}
\defval{data/test/vessels_interval_only}{14}
\defval{data/train/glyphs}{15,184}
\defval{data/train/vessels}{3,509}
\defval{data/undated}{2}
\defval{data/undated/vessels}{1}
\defval{data/vessels}{4,280}
\defval{dino-complete-dark/phase8/char_prior/vessel/n}{279}
\defval{dino-complete/lag/1/ed}{0.008}
\defval{dino-complete/lag/1/hi}{0.027}
\defval{dino-complete/lag/1/lo}{\ensuremath{-}0.011}
\defval{dino-complete/lag/2/ed}{0.103}
\defval{dino-complete/lag/2/hi}{0.137}
\defval{dino-complete/lag/2/lo}{0.068}
\defval{dino-complete/lag/5/ed}{0.182}
\defval{dino-complete/phase8/char_prior/vessel/n}{395}
\defval{dino-dark/lag/1/ed}{0.026}
\defval{dino-dark/lag/4/n}{20}
\defval{dino-dark/lag/5/ed}{0.174}
\defval{dino-dark/phase8/char_bow/C}{30}
\defval{dino-dark/phase8/char_prior/vessel/n}{523}
\defval{dino-light/phase8/char_prior/vessel/n}{381}
\defval{dino/adj/CQE-CQL/n}{24}
\defval{dino/adj/Shang-WZE/ed}{0.025}
\defval{dino/adj/Shang-WZE/hi}{0.039}
\defval{dino/adj/Shang-WZE/lo}{0.011}
\defval{dino/adj/WZL-CQE/ed}{0.043}
\defval{dino/adj/WZL-CQE/hi}{0.078}
\defval{dino/adj/WZL-CQE/lo}{0.011}
\defval{dino/adj/WZL-CQE/n}{37}
\defval{dino/adj/WZM-WZL/ed}{0.008}
\defval{dino/adj/WZM-WZL/hi}{0.020}
\defval{dino/adj/WZM-WZL/lo}{\ensuremath{-}0.004}
\defval{dino/chars/n}{537}
\defval{dino/chars/nexp}{27}
\defval{dino/chars/nraw}{57}
\defval{dino/lag/1/ed}{0.017}
\defval{dino/lag/1/hi}{0.025}
\defval{dino/lag/1/lo}{0.010}
\defval{dino/lag/5/ed}{0.173}
\defval{dino/lag/5/hi}{0.227}
\defval{dino/lag/5/lo}{0.115}
\defval{dino/lvl/lag1/d}{0.843}
\defval{dino/lvl/lag2/d}{0.863}
\defval{dino/lvl/lag3/d}{0.895}
\defval{dino/lvl/same_phase/d}{0.828}
\defval{dino/lvl/same_vessel/d}{0.703}
\defval{dino/marker1/char}{相}
\defval{dino/marker1/q}{0.03}
\defval{dino/marker2/char}{伐}
\defval{dino/marker6/char}{保}
\defval{dino/marker6/p-dino-dark}{0.73}
\defval{dino/phase8/char_bow/C}{100}
\defval{dino/phase8/char_prior/vessel/acc}{60.7}
\defval{dino/phase8/char_prior/vessel/n}{756}
\defval{dino/phase8/lenle2/share}{69.0}
\defval{dino/phase8/ordinal+char/vessel/acc}{66.7}
\defval{dino/phase8/ordinal/vessel/acc}{54.1}
\defval{dino/phase8/softmax+char/vessel/acc}{66.8}
\defval{dino/phase8/softmax/charcentered+char/vessel/acc}{63.2}
\defval{dino/phase8/softmax/vessel/acc}{54.5}
\defval{dino/region/CQ/n}{4}
\defval{dino/region/ZG/n}{0}
\defval{seeds/leak/all}{4.3}
\defval{seeds/leak/dark}{6.5}
\defval{seeds/n}{10}
\defval{seeds/name/dark/phase8/dino+char-vs-char/mean}{+2.8}
\defval{seeds/owner/all/dynasty4/char/acc}{77.3}
\defval{seeds/owner/all/dynasty4/dino+char/acc}{80.8}
\defval{seeds/owner/all/phase8/bow/acc}{61.3}
\defval{seeds/owner/all/phase8/bowcv-vs-bow/mean}{+1.0}
\defval{seeds/owner/all/phase8/char/acc}{61.5}
\defval{seeds/owner/all/phase8/char/mae}{0.74}
\defval{seeds/owner/all/phase8/char/n}{763}
\defval{seeds/owner/all/phase8/clip+char-vs-char/mean}{+5.5}
\defval{seeds/owner/all/phase8/clip+img+char-vs-img+char/mean}{+2.3}
\defval{seeds/owner/all/phase8/clip/acc}{51.2}
\defval{seeds/owner/all/phase8/dino+bow-vs-bow/mean}{+4.0}
\defval{seeds/owner/all/phase8/dino+bow-vs-bow/npos}{10}
\defval{seeds/owner/all/phase8/dino+char-vs-char/mean}{+5.4}
\defval{seeds/owner/all/phase8/dino+char-vs-char/npos}{10}
\defval{seeds/owner/all/phase8/dino+char-vs-char/sd}{2.0}
\defval{seeds/owner/all/phase8/dino+char/acc}{66.9}
\defval{seeds/owner/all/phase8/dino+char/mae}{0.53}
\defval{seeds/owner/all/phase8/dino+char_w-vs-char/mean}{+6.0}
\defval{seeds/owner/all/phase8/dino+char_w-vs-char/npos}{10}
\defval{seeds/owner/all/phase8/dino+char_w/lam_med}{0.5}
\defval{seeds/owner/all/phase8/dino+char_w/nlamlt1}{10}
\defval{seeds/owner/all/phase8/dino+img+char-vs-img+char/mean}{+2.8}
\defval{seeds/owner/all/phase8/dino+img+char-vs-img+char/npos}{10}
\defval{seeds/owner/all/phase8/dino-vs-char/mean}{\ensuremath{-}9.0}
\defval{seeds/owner/all/phase8/dino/acc}{52.5}
\defval{seeds/owner/all/phase8/dino/charcentered/acc}{30.4}
\defval{seeds/owner/all/phase8/dino/charcentered/glyph_acc}{25.4}
\defval{seeds/owner/all/phase8/dino/glyph_acc}{40.1}
\defval{seeds/owner/all/phase8/dino/shuffled/acc}{18.7}
\defval{seeds/owner/all/phase8/dino/unseen_acc}{32.8}
\defval{seeds/owner/all/phase8/dinop+char-vs-char/mean}{+5.6}
\defval{seeds/owner/all/phase8/dinop+char-vs-dino+char/mean}{+0.2}
\defval{seeds/owner/all/phase8/dinop+img+char-vs-dino+img+char/mean}{\ensuremath{-}0.3}
\defval{seeds/owner/all/phase8/dinop+img+char-vs-img+char/mean}{+2.5}
\defval{seeds/owner/all/phase8/img+char-vs-char/mean}{+2.4}
\defval{seeds/owner/all/phase8/img+char-vs-char/npos}{9}
\defval{seeds/owner/all/phase8/img/acc}{38.9}
\defval{seeds/owner/all/phase8/img/unseen_acc}{22.4}
\defval{seeds/owner/all/phase8/len1/dino+char-vs-char/mean}{+8.5}
\defval{seeds/owner/all/phase8/len1/img+char-vs-char/mean}{+4.4}
\defval{seeds/owner/all/phase8/len1/share}{45.0}
\defval{seeds/owner/all/phase8/lenge6/dino+char-vs-char/mean}{\ensuremath{-}1.2}
\defval{seeds/owner/all/phase8/lenge6/dino+char-vs-char/npos}{3}
\defval{seeds/owner/all/phase8/lenge6/dino+char_w-vs-char/mean}{+1.4}
\defval{seeds/owner/all/phase8/lenge6/dino+char_w-vs-char/npos}{5}
\defval{seeds/owner/all/phase8/majority/acc}{38.2}
\defval{seeds/owner/all/phase8/majority_glyph/unseen_acc}{12.6}
\defval{seeds/owner/complete/phase8/char/acc}{37.2}
\defval{seeds/owner/complete/phase8/char/n}{381}
\defval{seeds/owner/complete/phase8/dino+char-vs-char/mean}{+6.0}
\defval{seeds/owner/complete_dark/phase8/char/n}{276}
\defval{seeds/owner/complete_dark/phase8/dino+char-vs-char/mean}{+5.7}
\defval{seeds/owner/complete_dark/phase8/dino+char-vs-char/npos}{8}
\defval{seeds/owner/complete_dark/phase8/dino+img+char-vs-img+char/mean}{\ensuremath{-}0.7}
\defval{seeds/owner/complete_dark/phase8/dino+img+char-vs-img+char/npos}{5}
\defval{seeds/owner/complete_dark/phase8/dino+img+char-vs-img+char/sd}{5.9}
\defval{seeds/owner/dark/dynasty4/dino+char-vs-char/mean}{+4.0}
\defval{seeds/owner/dark/dynasty4/dino+char-vs-char/npos}{10}
\defval{seeds/owner/dark/dynasty4/dino+img+char-vs-img+char/mean}{+1.5}
\defval{seeds/owner/dark/dynasty4/dino+img+char-vs-img+char/npos}{7}
\defval{seeds/owner/dark/phase8/bowcv-vs-bow/mean}{+1.4}
\defval{seeds/owner/dark/phase8/bright+char-vs-char/mean}{+1.6}
\defval{seeds/owner/dark/phase8/char/n}{530}
\defval{seeds/owner/dark/phase8/clip+char-vs-char/mean}{+4.9}
\defval{seeds/owner/dark/phase8/clip+char-vs-char/npos}{10}
\defval{seeds/owner/dark/phase8/clip+img+char-vs-img+char/mean}{+0.9}
\defval{seeds/owner/dark/phase8/dino+bow-vs-bow/mean}{+3.8}
\defval{seeds/owner/dark/phase8/dino+bow-vs-bow/npos}{10}
\defval{seeds/owner/dark/phase8/dino+char-vs-char/dmae}{\ensuremath{-}0.15}
\defval{seeds/owner/dark/phase8/dino+char-vs-char/max}{+6.8}
\defval{seeds/owner/dark/phase8/dino+char-vs-char/mean}{+4.6}
\defval{seeds/owner/dark/phase8/dino+char-vs-char/min}{+1.1}
\defval{seeds/owner/dark/phase8/dino+char-vs-char/npos}{10}
\defval{seeds/owner/dark/phase8/dino+char-vs-char/sd}{1.8}
\defval{seeds/owner/dark/phase8/dino+geom+char-vs-geom+char/mean}{+1.6}
\defval{seeds/owner/dark/phase8/dino+img+bow-vs-img+bow/mean}{+2.1}
\defval{seeds/owner/dark/phase8/dino+img+bow-vs-img+bow/npos}{8}
\defval{seeds/owner/dark/phase8/dino+img+char-vs-img+char/mean}{+0.8}
\defval{seeds/owner/dark/phase8/dino+img+char-vs-img+char/npos}{6}
\defval{seeds/owner/dark/phase8/dino+img+char-vs-img+char/sd}{2.1}
\defval{seeds/owner/dark/phase8/dino+img+char_w-vs-img+char_w/mean}{+2.6}
\defval{seeds/owner/dark/phase8/dino+img+char_w-vs-img+char_w/npos}{9}
\defval{seeds/owner/dark/phase8/dino+img+char_w-vs-img+char_w/sd}{1.7}
\defval{seeds/owner/dark/phase8/dino+img+char_w/lam_med}{0.25}
\defval{seeds/owner/dark/phase8/dino/acc}{47.2}
\defval{seeds/owner/dark/phase8/dino/shuffled/acc}{16.6}
\defval{seeds/owner/dark/phase8/dino/unseen_acc}{31.4}
\defval{seeds/owner/dark/phase8/geom+char-vs-char/mean}{+3.2}
\defval{seeds/owner/dark/phase8/geom+char-vs-char/npos}{10}
\defval{seeds/owner/dark/phase8/hog+char-vs-char/mean}{+3.6}
\defval{seeds/owner/dark/phase8/hog+img+char-vs-img+char/mean}{+2.0}
\defval{seeds/owner/dark/phase8/hog+img+char-vs-img+char/npos}{9}
\defval{seeds/owner/dark/phase8/hog/acc}{36.9}
\defval{seeds/owner/dark/phase8/hog/unseen_acc}{18.6}
\defval{seeds/owner/dark/phase8/img+char-vs-char/mean}{+4.0}
\defval{seeds/owner/dark/phase8/img+char-vs-char/npos}{10}
\defval{seeds/owner/dark/phase8/img/unseen_acc}{22.7}
\defval{seeds/owner/dark/phase8/len1/clip+char-vs-char/mean}{+6.5}
\defval{seeds/owner/dark/phase8/len1/dino+char-vs-char/mean}{+6.8}
\defval{seeds/owner/dark/phase8/majority/acc}{30.3}
\defval{seeds/owner/dark/phase8/majority_glyph/unseen_acc}{15.6}
\defval{seeds/owner/light/phase8/char/n}{375}
\defval{seeds/owner/light/phase8/clip+char-vs-char/mean}{\ensuremath{-}2.3}
\defval{seeds/owner/light/phase8/dino+char-vs-char/mean}{\ensuremath{-}3.9}
\defval{seeds/owner/light/phase8/dino+char-vs-char/npos}{0}
\defval{seeds/owner/light/phase8/dino+char_w-vs-char/mean}{+3.4}
\defval{seeds/owner/light/phase8/dino+char_w-vs-char/npos}{10}
\defval{seeds/owner/light/phase8/dino+char_w/lam_med}{0.25}
\defval{seeds/owner/light/phase8/dino+img+char_w-vs-img+char_w/mean}{+2.0}
\defval{seeds/owner/light/phase8/dino+img+char_w-vs-img+char_w/npos}{7}
\defval{seeds/owner/light/phase8/dino/acc}{50.9}
\defval{seeds/owner/light/phase8/len1/dino+char-vs-char/mean}{\ensuremath{-}3.2}
\defval{seeds/owner/light/phase8/majority/acc}{47.3}

%% file: sections/abstract.tex
\begin{abstract}
Bronze inscriptions are a major written source for early China, and dating them from the form of their script is a specialist skill. We ask whether glyph images date a vessel beyond what its characters already say, and find that the answer depends on what is controlled.
We encode \val{data/glyphs} glyph images with frozen vision models, train linear probes, aggregate glyphs into a vessel-level date by a naive-Bayes rule, and compare with two lexical baselines that see only which characters a vessel carries.
Averaged over \val{seeds/n} owner-level splits, form uncontrolled raises vessel-level accuracy over eight periods by \val{seeds/owner/all/phase8/dino+char-vs-char/mean} points. But the images are ink rubbings and hand tracings in a mix that varies by period. Retrained on rubbings alone, form adds \val{seeds/owner/dark/phase8/dino+char-vs-char/mean} points over character identity, and nothing within tracings. Yet eight low-level image statistics, mostly the glyph's proportions, add nearly as much (\val{seeds/owner/dark/phase8/img+char-vs-char/mean}), and over them the glyph embeddings add only \val{seeds/owner/dark/phase8/dino+img+char-vs-img+char/mean}, positive on \val{seeds/owner/dark/phase8/dino+img+char-vs-img+char/npos} of \val{seeds/n} splits, and nothing on characters the database did not truncate. The proportions themselves change with period: glyphs grow taller in late Chunqiu and early Zhanguo, consistent with paleographic descriptions of parts of that script, though expert dates may draw on such cues.
Splitting by vessel name rather than by owner inflates the lexical baseline and hides much of the gain.
Forms of the same character also drift apart as the gap between periods grows, within rubbings as well as overall, but most variation in form lies between vessels of one period.
We release embeddings, image statistics, metadata, splits and scripts. Image-based studies of historical scripts should control for how the images were made, test against low-level image statistics, and keep objects of one owner on one side of the split.
\end{abstract}

%% file: sections/intro.tex
\section{Introduction}
\label{sec:intro}

The bronze vessels of Shang and Zhou China carry cast inscriptions that are a major contemporary written source for the period, and what they tell a historian depends on when they were made.
Specialists date a vessel from its shape, its decoration, the content of its inscription, and the way the characters are written (\citealp[ch.~4]{shaughnessy1991sources}; \citealp[pp.~1--4]{wang1999xizhou}).
The last kind of evidence, the script itself, is the least explicit: it is learned from thousands of rubbings and rarely stated in a testable form.

Computational work has taken up the other kinds of evidence, dating bronze \emph{ding} from photographs of shape and decoration \citep{zhou2023bronzeding} and dating inscriptions from their transcribed wording, as BIRD does for bronzes \citep{hua2025bird} and Ithaca for Greek \citep{assael2022ithaca}.
A transcription, however, discards the form of each glyph. We ask: \emph{does the form of a glyph say anything about date that its identity does not?}

Our answer is a sequence of estimates, each under one more control than the last, and we lead with the controlled one.
We encode \val{data/glyphs} bronze-inscription glyph images with frozen general-purpose vision models \citep{oquab2024dinov2,radford2021clip}, train linear probes to predict one of eight periods, and combine a vessel's glyphs with a naive-Bayes rule. Every gain is measured against a lexical baseline that sees only which characters a vessel carries, on held-out vessels grouped by owner.
All numbers are means over \val{seeds/n} random owner-level splits.
\emph{Uncontrolled}, form adds \val{seeds/owner/all/phase8/dino+char-vs-char/mean} points of vessel-level accuracy to the lexicon (\val{seeds/owner/all/phase8/char/acc}\% to \val{seeds/owner/all/phase8/dino+char/acc}\%). This number should not be quoted alone: the images come from two documentation media, ink rubbings and hand tracings, whose mix differs from period to period.
\emph{With the medium held fixed}, by retraining and testing on rubbings alone, form adds \val{seeds/owner/dark/phase8/dino+char-vs-char/mean} points over character identity; on hand tracings, form adds nothing.
\emph{With low-level image statistics also given to the baseline}, the picture changes. Eight numbers about each glyph image, its crop geometry and ink density with no stroke shape, add nearly as much within rubbings as the glyph embeddings (\val{seeds/owner/dark/phase8/img+char-vs-char/mean}), and over this stronger baseline the embeddings add only \val{seeds/owner/dark/phase8/dino+img+char-vs-img+char/mean}, positive on \val{seeds/owner/dark/phase8/dino+img+char-vs-img+char/npos} of \val{seeds/n} splits. Most of the eight numbers' gain comes from the three that describe the glyph's proportions, so the signal is coarse: glyphs grow taller from Western Zhou to late Chunqiu and early Zhanguo, consistent with paleographic descriptions of parts of the Chunqiu script \citep{zhang1981biaoji,qiu2013wenzixue}, though expert dates may themselves draw on such cues.
The gain over the lexicon holds against a second, discriminative lexical baseline and on characters the database did not truncate, where, however, the embeddings add nothing over image statistics. It also depends on the split, since vessels of one owner often share a text, and a split that lets them fall on both sides inflates the lexical baseline by \val{seeds/leak/dark} points within rubbings and hides much of the gain from form.
Form also changes systematically over time: forms of the same character drift apart as the gap between periods grows, including within rubbings. But most of the variation in form lies between vessels of the same period, which is why its contribution to dating is modest.

Our contributions are:
\begin{itemize}
\item An evaluation protocol for dating bronze inscriptions from glyph images: owner-level split, two lexical baselines, a prior-corrected aggregation rule, and controls for label shuffling, character identity, medium and image statistics (\S\S\ref{sec:data}--\ref{sec:method}).
\item A controlled estimate of what form adds to the lexicon, reported as a descending sequence: within rubbings most of it is matched by the glyph's proportions (\S\ref{sec:dating}).
\item A measurement of how glyph forms change over time: change grows with the gap between periods, is robust to the medium, and is spread across characters (\S\ref{sec:drift}).
\end{itemize}

%% file: sections/related.tex
\section{Related Work}
\label{sec:related}

\paragraph{Computation for early Chinese scripts.}
Most work on early Chinese scripts is about recognition and decipherment: oracle-bone datasets and decipherment methods \citep{wang2024hustobc,wang2024p3}, bronze glyph recognition with adapted vision-language encoders \citep{zhou2026laddermoe}, and restoration of damaged inscriptions \citep{wang2025inscription}.
Where evolution is studied, it is evolution \emph{across script stages}: datasets and models follow a character from oracle-bone through bronze, seal and later scripts \citep{guan2024evobc,fu2026tracing}, and benchmarks ask large models to recognise script types, analyse glyph structure or explain how a character evolved \citep{chen2025obibench,zhou2026ancientbench,li2026chronicles,li2026jiezi,song2026gevo}.
We ask a finer question: does form change measurably \emph{within} one script, from phase to phase, and can that change date an object?
The nearest work is \citet{yuan2024rgnn}, who classify oracle-bone font groups, which specialists use as a basis for dating. \citet{ma2026paleography} names periodisation as an open problem for computational paleography.

\paragraph{Dating texts and documents.}
Dating from text is an established NLP task \citep{popescu2015semeval}. Ithaca dates Greek inscriptions from their transcriptions \citep{assael2022ithaca}; BIRD \citep{hua2025bird} dates Chinese bronze inscriptions from transcribed text with allograph-aware masked language modelling.
BIRD is our nearest neighbour: like our character-identity baseline, it sees \emph{which} characters an inscription writes, not \emph{how} they are written. Its best model reaches 85.19\% four-way dynasty accuracy \citep[Table~4]{hua2025bird}; its corpus, labels and splits differ from ours, so this is a reference point, not a comparison.
Image-based dating has mostly studied handwriting on manuscripts: medieval charters \citep{wahlberg2016dating,he2016dating}, Latin manuscripts in the CLaMM competitions \citep{cloppet2016clamm,cloppet2017clamm}, Greek papyri \citep{paparrigopoulou2023palit,pavlopoulos2024explainable,degregorio2024helldate}, and the Dead Sea Scrolls, calibrated against radiocarbon dates \citep{popovic2025enoch}.
\citet{west2024papyri} date individual characters and combine them into a date for a papyrus fragment, the closest parallel to our vessel-level aggregation.
For bronzes, \citet{zhou2023bronzeding} date \emph{ding} vessels from photographs of shape and decoration. To our knowledge, no prior work dates bronze inscriptions from glyph images.

\paragraph{Probes and shortcuts.}
We read frozen representations with linear probes \citep{alain2017probes} and, following \citet{hewitt2019control}, compare probe accuracy with control tasks rather than taking it at face value.
Our medium control addresses shortcut learning \citep{geirhos2020shortcut}: a classifier can succeed on a cue that correlates with the label but has nothing to do with the property of interest, here the medium through which a glyph was documented.

%% file: sections/data.tex
\section{Data}
\label{sec:data}

\paragraph{Source.}
We use a glyph database that we compiled ourselves. Its bronze-inscription part consists of single-glyph crops from the rubbings and hand tracings published in the \emph{Yin Zhou jinwen jicheng} \citep{jicheng}, the standard corpus of Shang and Zhou bronze inscriptions. Each glyph is stored with the character it writes, the vessel name and the vessel's date as recorded in the database; we do not re-date any vessel.
The database was built for browsing, so it stores only thumbnails of about 128\,px on the long side. Its bronze part holds \val{data/glyphs} glyph images of \val{data/chars} characters from \val{data/vessels} vessels.
It also keeps at most 24 exemplars per character, and it keeps the first 24 in chronological order: for \val{data/cap/sorted} of the \val{data/cap/chars} characters that reach the cap, the retained exemplars are sorted by period. Frequent characters therefore survive mainly in early periods. They make up \val{data/cap/Shang}\% of Shang glyphs but only \val{data/cap/ZG-L}\% of late Zhanguo glyphs. The other \val{data/complete/chars} characters fall below the cap, so their exemplars should be complete; \S\ref{sec:dating} repeats the main comparison on them alone.

\paragraph{Period labels.}
The database uses \val{data/rawperiods} distinct date strings. We map them onto ten conventional phases: Shang; early, middle and late Western Zhou (WZ); early, middle and late Chunqiu (CQ, Spring and Autumn); and early, middle and late Zhanguo (ZG, Warring States).
Middle Chunqiu and middle Zhanguo have only 6 and 4 vessels, so we do not treat them as classes, leaving eight target periods (Table~\ref{tab:data}). A middle-phase date, a disjunction such as \zh{商或西周早期} `Shang or early WZ', or a bare dynasty name becomes an interval label; \val{data/interval} glyphs (\val{data/interval_pct}\%) carry one (Appendix~\ref{app:periods}). Interval-labelled glyphs are never evaluated and enter training only for the ordinal probe of Appendix~\ref{app:grid}.
For coarse evaluation we collapse the eight periods into four dynasties: Shang, WZ, CQ and ZG.

\paragraph{Owner-level split.}
A vessel is the unit that is dated, and glyphs from one inscription share hand, casting and documentation. So do vessels of one owner, who often cast several with one text, such as \zh{庚嬴卣} and \zh{庚嬴鼎}, or a whole bell set. We therefore split by owner.
Each vessel name is reduced to an owner stem, and all vessels sharing a stem fall on the same side, even when the database dates them differently (Appendix~\ref{app:impl}). This merges \val{data/groups/multi_names} vessel names into \val{data/groups/multi} groups. We target 20\% of vessels for testing, stratified by period; because owner groups are moved whole, the test side ends up with \val{data/test/vessel_pct}\% of dated vessels.
This leaves \val{data/train/vessels} training vessels (\val{data/train/glyphs} glyphs) and \val{data/test/vessels} test vessels (\val{data/test/glyphs} glyphs), of which \val{data/test/vessels_interval_only} carry only interval labels and are never scored, leaving \val{data/test/vessels_exact} exactly dated test vessels; \val{data/undated/vessels} vessel with \val{data/undated} glyphs has no usable date and is in neither split. \val{data/test/unseen_chars} test characters never occur in training.
Test inscriptions are short in this release: the median test vessel contributes \val{data/test/median_glyphs} glyphs, and \val{dino/phase8/lenle2/share}\% contribute at most two.

\paragraph{Documentation medium.}
Glyph images are crops either from ink rubbings (\zh{拓片}, light strokes on a dark ground) or from hand tracings (\zh{摹本}, dark strokes on a light ground). We label an image as a tracing when its border is brighter than mid-grey: \val{data/light/pct}\% of all images, ranging from \val{data/light/WZ-M}\% in WZ-M to \val{data/light/Shang}\% in Shang (Table~\ref{tab:data}). The medium thus carries information about date that has nothing to do with the script (\S\ref{sec:medium}).

\begin{table}[t]
\centering\small
\setlength{\tabcolsep}{3pt}
\input{tables/tab_data}
\caption{Data by period. \emph{Ves.}: vessels. \emph{Test}: held-out vessels. \emph{Trac.}: share (\%) of images that are hand tracings rather than rubbings. Interval-labelled glyphs are never evaluated.}
\label{tab:data}
\end{table}

\paragraph{Release.}
We release per-glyph metadata (character, vessel, date string, normalised label, owner group, split, medium flag, image identifier), embeddings, image statistics and probe outputs, with all scripts and split manifests. Every number in this paper can be recomputed from these files without the images, which we do not redistribute (Ethics Statement).

%% file: tables/tab_data.tex
\begin{tabular}{llrrrrr}
\toprule
Period &  & Glyphs & Ves. & Chars & Test & Trac. \\
\midrule
Shang & \zh{商} & 3,233 & 1,459 & 427 & 291 & 45.3 \\
WZ-E & \zh{西周早} & 3,819 & 880 & 666 & 182 & 25.5 \\
WZ-M & \zh{西周中} & 3,384 & 356 & 651 & 70 & 13.5 \\
WZ-L & \zh{西周晚} & 3,093 & 465 & 641 & 93 & 22.4 \\
CQ-E & \zh{春秋早} & 592 & 151 & 221 & 33 & 27.2 \\
CQ-L & \zh{春秋晚} & 1,284 & 145 & 318 & 32 & 36.7 \\
ZG-E & \zh{戰國早} & 610 & 116 & 213 & 23 & 30.0 \\
ZG-L & \zh{戰國晚} & 707 & 168 & 315 & 32 & 27.6 \\
\midrule
Interval label &  & 1,724 & 539 & 746 & -- & 31.4 \\
Total &  & 18,448 & 4,280 & 1,874 & 756 & 27.9 \\
\bottomrule
\end{tabular}

%% file: sections/method.tex
\section{Method}
\label{sec:method}

The goal is to test what the \emph{form} of a glyph reveals about date, so we keep the models simple (frozen encoders, linear probes, fixed combination rules) and spend the effort on baselines and controls.

\subsection{Glyph representations}
Each image is centred on a black square with a 10\% margin, resized to $224\times224$, and encoded by a frozen general-purpose vision model. We use two: DINOv2-base \citep{oquab2024dinov2}, taking the \texttt{[CLS]} token, and CLIP ViT-B/16 \citep{radford2021clip}, taking the image embedding. Embeddings are L2-normalised.
As a \emph{medium control} we also build an 8-dimensional ``embedding'' of low-level image statistics: border, centre and global mean intensity, global standard deviation, width, height, log aspect ratio, and the tracing flag of \S\ref{sec:data}. It encodes the documentation medium and the crop geometry, but essentially nothing about glyph shape.

\subsection{Dating probes}
\paragraph{Glyph probe.}
A multinomial logistic regression is trained on standardised embeddings of exactly dated training glyphs ($C{=}1$). It gives $p_\theta(k \mid x)$ for each period $k$. An ordinal probe that also trains on interval-labelled glyphs does no better (Appendix~\ref{app:grid}).

\paragraph{Lexical baselines.}
The characters on a vessel are informative about date even when their form is ignored: formulae, titles and graphs fall in and out of use, the evidence a text-only dater such as BIRD \citep{hua2025bird} exploits.
We use two lexical baselines. \emph{Character identity} (CharID) estimates $p(k \mid c)$ from training counts of character $c$, smoothed with a Dirichlet prior of total weight 1 centred on the global period distribution, to which unseen characters fall back. It is generative and treats each glyph as a separate observation.
\emph{Bag of characters} (BoC) is a discriminative alternative: a multinomial logistic regression on a vessel's vector of character counts, trained on the exactly dated training vessels. It sees the whole inscription at once and can weight characters against each other. Its regularisation is chosen by 5-fold cross-validation over training vessels grouped by owner; the probes keep $C{=}1$, so any tuning favours the baseline.

\paragraph{Vessel aggregation and fusion.}
Let $\pi(k)$ be the period distribution of exactly dated training glyphs. A probe's output $p_\theta(k \mid x_i)$ already contains this prior, so a vessel $v$ with glyphs $\{(x_i, c_i)\}_{i\in v}$ is dated by a naive-Bayes combination that counts the prior once and adds the \emph{evidence} $e_{s,i}(k) = \log p_s(k \mid \cdot_i) - \log \pi(k)$ of each glyph $i$ under each source $s$:
\begin{equation}
\hat{y}(v) = \arg\max_k \Big[\log \pi(k) + \sum_{i\in v} \sum_{s} e_{s,i}(k)\Big],
\label{eq:fusion}
\end{equation}
where $s$ ranges over the sources being fused (glyph probe, CharID, image statistics). Dropping a source gives the corresponding single-source dater. For BoC, the vessel-level posterior is used directly; when BoC is fused with a probe, its log-odds against the prior are spread evenly over the vessel's glyphs so that Eq.~\ref{eq:fusion} applies unchanged.
Summing posteriors instead would count $\log\pi$ once per glyph and source and push long inscriptions towards the majority period. All sources are weighted 1:1. As a check on this choice, a \emph{tuned} variant scales the glyph term to $\lambda\, n_v^{-\beta} \sum_{i\in v} e_{\theta,i}$, with $\lambda \in \{\frac14, \frac12, 1, 2, 4\}$ and $\beta \in \{0, \frac12, 1\}$ ($\beta{=}1$ averages the glyph evidence) chosen anew in each split, for every model and baseline, by 3-fold cross-validation over its training vessels grouped by owner. Character identity keeps weight 1, and nothing is tuned on the test set.

\subsection{Controls}
\label{sec:controls}
A probe can succeed for reasons other than the script, so we use four controls, and report two majority baselines: the majority period of training vessels for vessel-level metrics and of training glyphs for glyph-level ones (long inscriptions make the two differ).
(i) \emph{Shuffled labels}: we retrain on permuted training periods \citep{hewitt2019control}.
(ii) \emph{Character-centred embeddings}: we subtract each character's mean training embedding. The probe can then use only variation \emph{within} a character, not which character it is.
(iii) \emph{Unseen characters}: we report glyph-level accuracy on test characters that are absent from training.
(iv) \emph{Medium and image statistics}: we retrain and retest every model on rubbings only and on tracings only, so that within each subset the medium is held fixed, and on all images we re-encode the tracings with inverted intensities so that every glyph is light on dark (\emph{polarity-normalised}). We also probe the image-statistics embedding, alone and fused with Eq.~\ref{eq:fusion}, and compare glyph + image statistics + lexicon with image statistics + lexicon; the gain in that comparison is what the embeddings add beyond eight numbers about the glyph image. We further split the eight into geometry (width, height, log aspect ratio) and intensity (the three mean intensities and the standard deviation).

\paragraph{Statistics.}
We redraw the owner-level split with \val{seeds/n} seeds and report means over splits, with the standard deviation and the number of splits on which a gain is positive. The splits redraw the test set from one pool, so they overlap and are not independent replications; their spread shows how much a number depends on the split, and we do not mark individual cells as significant. For the split of seed 0, Appendix~\ref{app:seeds} adds 95\% bootstrap intervals over test vessels, a paired bootstrap of differences and exact McNemar tests.

\subsection{Measuring drift}
\label{sec:drift-method}
For the descriptive analysis in \S\ref{sec:drift} we use every exactly dated glyph, from training and test alike. The unit of analysis is a (vessel, character) pair: we take the mean of its glyph embeddings and renormalise it, so that a long inscription repeating a character counts only once.
For a character with at least two vessels in each of periods $a$ and $b$, we measure how far its two sets of forms $A$ and $B$ lie apart with the energy distance \citep{szekely2013energy}:
$\mathcal{E}(A,B) = 2\,\mathbb{E}\|a-b\| - \mathbb{E}\|a-a'\| - \mathbb{E}\|b-b'\|$.
The within-set expectations exclude self-pairs, so that small sets are not biased upward. $\mathcal{E}$ is zero in expectation when both sets are drawn from the same distribution.
We average $\mathcal{E}$ over characters, with 95\% bootstrap intervals over characters. As a baseline we recompute it after shuffling period labels within each character.
To find \emph{marker characters}, we compute for each character the mean distance between vessels of different periods minus the mean distance between vessels of the same period. We test this against 9,999 permutations of the period labels and control the false discovery rate over characters \citep{benjamini1995fdr}.

%% file: sections/rq1_dating.tex
\section{Can Glyph Form Date a Vessel?}
\label{sec:dating}

\begin{table*}[t]
\centering\footnotesize
\setlength{\tabcolsep}{4pt}
\input{tables/tab_main}
\caption{Dating accuracy (\%) on held-out vessels, mean over \val{seeds/n} owner-level splits (\val{seeds/owner/all/phase8/char/n} test vessels on average).
\emph{Glyph}: per-glyph accuracy. \emph{Vessel}: after aggregating a vessel's glyphs (Eq.~\ref{eq:fusion}); \emph{SD}: its standard deviation over splits. \emph{F1}: vessel macro-F1. $\pm$1: dated within one period. \emph{MAE}: mean absolute error in periods. \emph{Unseen}: glyph accuracy on characters absent from training, where character identity falls back to the prior.
\emph{Majority class}: most frequent training label, over glyphs or over vessels (\S\ref{sec:method}). \emph{CharID}: character identity; \emph{BoC}: bag of characters. Bold: best in column. Seed 0 alone, with bootstrap intervals: Appendix Table~\ref{tab:main_s0}.}
\label{tab:main}
\end{table*}

We read Table~\ref{tab:main} in four steps. Each step adds a control that the one before it lacked. All numbers are means over the \val{seeds/n} owner-level splits.

\paragraph{Form carries period signal.}
The DINOv2 probe assigns the correct one of eight periods to \val{seeds/owner/all/phase8/dino/glyph_acc}\% of test glyphs and to \val{seeds/owner/all/phase8/dino/acc}\% of test vessels. The majority class reaches \val{seeds/owner/all/phase8/majority/acc}\% and the shuffled-label control \val{seeds/owner/all/phase8/dino/shuffled/acc}\%. CLIP is slightly weaker (\val{seeds/owner/all/phase8/clip/acc}\%).
The probe does not merely memorise characters. On characters absent from training, it dates \val{seeds/owner/all/phase8/dino/unseen_acc}\% of glyphs, against \val{seeds/owner/all/phase8/majority_glyph/unseen_acc}\% for the majority glyph label and \val{seeds/owner/all/phase8/img/unseen_acc}\% for the image-statistics probe introduced below. With character-centred embeddings, which hide which character is written, vessel accuracy falls to \val{seeds/owner/all/phase8/dino/charcentered/acc}\%, below the majority class but well above shuffled labels, while glyph accuracy (\val{seeds/owner/all/phase8/dino/charcentered/glyph_acc}\%) and macro-F1 stay far above it.

\paragraph{The lexicon is the stronger cue.}
Knowing only \emph{which} characters a vessel carries dates \val{seeds/owner/all/phase8/char/acc}\% of vessels, clearly more than the glyph probe alone (difference \val{seeds/owner/all/phase8/dino-vs-char/mean} points), so any claim for form has to be made against this baseline.
Fusing the two raises vessel accuracy to \val{seeds/owner/all/phase8/dino+char/acc}\% (\val{seeds/owner/all/phase8/dino+char-vs-char/mean} points, SD \val{seeds/owner/all/phase8/dino+char-vs-char/sd}, positive on \val{seeds/owner/all/phase8/dino+char-vs-char/npos} of \val{seeds/n} splits), lowers MAE from \val{seeds/owner/all/phase8/char/mae} to \val{seeds/owner/all/phase8/dino+char/mae} periods, and for dynasties takes accuracy from \val{seeds/owner/all/dynasty4/char/acc}\% to \val{seeds/owner/all/dynasty4/dino+char/acc}\%. CLIP shows the same gain (\val{seeds/owner/all/phase8/clip+char-vs-char/mean}).
The controls below show that part of this gain has another source and locate the rest.

\begin{table}[t]
\centering\footnotesize
\setlength{\tabcolsep}{1.3pt}
\input{tables/tab_medium}
\caption{Gain from DINOv2 glyph form over a lexical baseline under medium controls (vessel accuracy, \%, 8 periods; mean over \val{seeds/n} owner-level splits).
\emph{Lexicon}: the baseline the probe is added to (\emph{CharID}: character identity; \emph{BoC}: bag of characters; \emph{+\,img.}: image statistics on both sides).
\emph{Base}: lexical baseline; \emph{+Glyph}: after fusion. $\Delta\pm$SD: mean paired difference and its SD over splits; $>$0: splits with a positive gain; $\Delta$MAE in periods; $\Delta_4$: gain for 4 dynasties.
Every model is retrained and retested on each subset (\emph{Uncapped}: characters below the 24-exemplar cap); \emph{polarity-normalised}: tracings inverted before encoding.
Test vessels per split: \val{seeds/owner/all/phase8/char/n}, \val{seeds/owner/dark/phase8/char/n}, \val{seeds/owner/light/phase8/char/n}, \val{seeds/owner/complete/phase8/char/n} and \val{seeds/owner/complete_dark/phase8/char/n} on average. Seed 0 alone: Appendix Table~\ref{tab:medium_s0}.}
\label{tab:medium}
\end{table}

\paragraph{Part of the gain is the documentation medium.}
\label{sec:medium}
Tracings and rubbings are unevenly spread over the periods (\S\ref{sec:data}) and look very different on our black canvas.
The image-statistics probe sees the medium and the crop geometry but no stroke shape. Alone it does not beat the majority class (\val{seeds/owner/all/phase8/img/acc}\% against \val{seeds/owner/all/phase8/majority/acc}\%), but it dates \val{seeds/owner/all/phase8/img/unseen_acc}\% of glyphs of unseen characters, and added to character identity it gains \val{seeds/owner/all/phase8/img+char-vs-char/mean} points (positive on \val{seeds/owner/all/phase8/img+char-vs-char/npos}).
Table~\ref{tab:medium} controls for the medium in four ways:
\begin{itemize}
\item \emph{Add image statistics to both sides.} The exact-period gain from glyph form shrinks to \val{seeds/owner/all/phase8/dino+img+char-vs-img+char/mean} points (positive on \val{seeds/owner/all/phase8/dino+img+char-vs-img+char/npos}); for CLIP to \val{seeds/owner/all/phase8/clip+img+char-vs-img+char/mean}.
\item \emph{Normalise polarity.} With tracings inverted to light on dark, the gain over character identity is \val{seeds/owner/all/phase8/dinop+char-vs-char/mean} and over character identity plus image statistics \val{seeds/owner/all/phase8/dinop+img+char-vs-img+char/mean}. Both match the unnormalised probe (differences \val{seeds/owner/all/phase8/dinop+char-vs-dino+char/mean} and \val{seeds/owner/all/phase8/dinop+img+char-vs-dino+img+char/mean}), so the medium cue survives inversion: it is not polarity alone but whatever else separates a drawn line from a rubbed one.
\item \emph{Retrain and retest on rubbings only.} Against character identity the gain remains: \val{seeds/owner/dark/phase8/dino+char-vs-char/mean} points (positive on \val{seeds/owner/dark/phase8/dino+char-vs-char/npos}), and \val{seeds/owner/dark/phase8/clip+char-vs-char/mean} for CLIP (positive on \val{seeds/owner/dark/phase8/clip+char-vs-char/npos}).
\item \emph{Retrain and retest on tracings only.} The gain vanishes: \val{seeds/owner/light/phase8/dino+char-vs-char/mean} points (positive on \val{seeds/owner/light/phase8/dino+char-vs-char/npos}), and \val{seeds/owner/light/phase8/clip+char-vs-char/mean} for CLIP.
\end{itemize}
Part of the headline gain is therefore a shortcut \citep{geirhos2020shortcut}: the probe has partly learned how a glyph was \emph{documented}, not how it was \emph{written}. The rest lies in the rubbings, which record the cast strokes directly.

\paragraph{What form adds within rubbings.}
The rubbing gain over character identity varies little between splits (SD \val{seeds/owner/dark/phase8/dino+char-vs-char/sd}). Fusion also changes MAE by \val{seeds/owner/dark/phase8/dino+char-vs-char/dmae} periods, and for dynasties it adds \val{seeds/owner/dark/dynasty4/dino+char-vs-char/mean} (positive on \val{seeds/owner/dark/dynasty4/dino+char-vs-char/npos}).
The image statistics, however, are not inert once the medium is fixed. Within rubbings they encode the glyph's crop geometry and ink density, and added to character identity they gain \val{seeds/owner/dark/phase8/img+char-vs-char/mean} points (positive on \val{seeds/owner/dark/phase8/img+char-vs-char/npos}), nearly as much as the glyph embeddings.
Against character identity \emph{plus} image statistics, DINOv2 adds only \val{seeds/owner/dark/phase8/dino+img+char-vs-img+char/mean} (SD \val{seeds/owner/dark/phase8/dino+img+char-vs-img+char/sd}, positive on \val{seeds/owner/dark/phase8/dino+img+char-vs-img+char/npos}); for dynasties \val{seeds/owner/dark/dynasty4/dino+img+char-vs-img+char/mean}. CLIP gives \val{seeds/owner/dark/phase8/clip+img+char-vs-img+char/mean}.
Most of what the glyph embeddings add within rubbings is thus also available from eight numbers about the glyph image, and mostly from three of them: added to character identity, the geometric statistics (width, height, log aspect ratio) gain \val{seeds/owner/dark/phase8/geom+char-vs-char/mean} (positive on \val{seeds/owner/dark/phase8/geom+char-vs-char/npos}), the intensity statistics \val{seeds/owner/dark/phase8/bright+char-vs-char/mean}; over geometry alone DINOv2 adds \val{seeds/owner/dark/phase8/dino+geom+char-vs-geom+char/mean} (Appendix Table~\ref{tab:imgsplit}).
A hand-crafted descriptor of stroke orientation (HOG; Appendix~\ref{app:hog}), with its regularisation tuned, adds \val{seeds/owner/dark/phase8/hog+char-vs-char/mean} within rubbings over character identity and \val{seeds/owner/dark/phase8/hog+img+char-vs-img+char/mean} over character identity plus image statistics (positive on \val{seeds/owner/dark/phase8/hog+img+char-vs-img+char/npos}), so some signal beyond the eight numbers is there; DINOv2 finds about as much once its evidence is reweighted (below).
On its own, the glyph probe dates \val{seeds/owner/dark/phase8/dino/acc}\% of rubbing vessels, against \val{seeds/owner/dark/phase8/majority/acc}\% for the majority class and \val{seeds/owner/dark/phase8/dino/shuffled/acc}\% for shuffled labels; on unseen characters it reaches \val{seeds/owner/dark/phase8/dino/unseen_acc}\%, against \val{seeds/owner/dark/phase8/majority_glyph/unseen_acc}\% for the majority glyph label and \val{seeds/owner/dark/phase8/img/unseen_acc}\% for the image-statistics probe.
Within tracings, one period dominates, and the probe barely beats the majority class (\val{seeds/owner/light/phase8/dino/acc}\% against \val{seeds/owner/light/phase8/majority/acc}\%).
A tracing is a hand copy, often made long after the vessel was cast, so its strokes are partly the copyist's.

\paragraph{Glyphs grow taller in late Chunqiu and early Zhanguo.}
The geometric signal has a paleographic reading. Within rubbings, averaged within and then across owners, the glyph box is \val{aspect/wz/hw} times as high as wide in Western Zhou and \val{aspect/cqlzge/hw} in late Chunqiu and early Zhanguo, \val{aspect/cqlzge-vs-wz/pct}\% taller [\val{aspect/cqlzge-vs-wz/lo}, \val{aspect/cqlzge-vs-wz/hi}]; late Zhanguo glyphs are squatter again (\val{aspect/ZG-L/hw}).
\citet{zhang1981biaoji} describes characters as ``mostly square'' in outline (\zh{字的個體外緣多作正方形}, p.~59) in a transitional phase of middle Western Zhou, ``oblong'' (\zh{字體為長方形}, p.~62) in early Chunqiu and ``mostly thin and oblong'' (\zh{多數為瘦長方形}, p.~63) in late Chunqiu; \citet[p.~53]{qiu2013wenzixue} notes ``especially narrow and long'' forms (\zh{字形特別狹長}) in some decorative Chunqiu inscriptions of eastern and southern states. Neither describes a change shared by all states (Limitations).
Part of our shift reflects which characters each period writes. After subtracting each character's mean shape, glyphs of late Chunqiu and early Zhanguo remain \val{aspect_cc/cqlzge-vs-wz/pct}\% [\val{aspect_cc/cqlzge-vs-wz/lo}, \val{aspect_cc/cqlzge-vs-wz/hi}] taller than Western Zhou glyphs of the same characters.
The dating signal in rubbings is thus partly a coarse change of style, which the control removes along with the artefacts.

\paragraph{Owner leakage.}
If we split by vessel name instead of by owner, vessels of one owner fall on both sides. The lexical baseline then gains \val{seeds/leak/all} points on all images and \val{seeds/leak/dark} within rubbings, and the rubbing gain from form over character identity falls to \val{seeds/name/dark/phase8/dino+char-vs-char/mean}. An owner's vessels repeat the owner's name and formulae, so a name-level split lets the lexicon memorise the owner's date and hides about two fifths of what form adds.

\paragraph{Character identity versus a bag of characters.}
Character identity enters Eq.~\ref{eq:fusion} glyph by glyph, so one might suspect that the gain depends on pairing each glyph's form with its own character. The bag of characters gives one posterior per vessel instead. It dates \val{seeds/owner/all/phase8/bow/acc}\% of vessels (character identity: \val{seeds/owner/all/phase8/char/acc}\%), and form adds to it about as much: \val{seeds/owner/all/phase8/dino+bow-vs-bow/mean} on all images and \val{seeds/owner/dark/phase8/dino+bow-vs-bow/mean} within rubbings (positive on \val{seeds/owner/all/phase8/dino+bow-vs-bow/npos} and \val{seeds/owner/dark/phase8/dino+bow-vs-bow/npos} of \val{seeds/n} splits). With image statistics on both sides, the gain within rubbings shrinks to \val{seeds/owner/dark/phase8/dino+img+bow-vs-img+bow/mean} (positive on \val{seeds/owner/dark/phase8/dino+img+bow-vs-img+bow/npos}): more than over character identity plus image statistics, but again not stable.
The baseline is tuned so that the comparison is fair: at a fixed $C{=}1$ the bag of characters is over-regularised, and tuning adds \val{seeds/owner/all/phase8/bowcv-vs-bow/mean} points (\val{seeds/owner/dark/phase8/bowcv-vs-bow/mean} within rubbings).

\paragraph{Uncapped characters.}
Restricting training and test to the \val{data/complete/chars} characters below the 24-exemplar cap (\S\ref{sec:data}) removes frequency as a cue to an early date. The lexicon then dates only \val{seeds/owner/complete/phase8/char/acc}\% of test vessels, and form adds \val{seeds/owner/complete/phase8/dino+char-vs-char/mean} (Table~\ref{tab:medium}).
Within uncapped rubbings the gain over character identity is \val{seeds/owner/complete_dark/phase8/dino+char-vs-char/mean} (positive on \val{seeds/owner/complete_dark/phase8/dino+char-vs-char/npos}); against character identity plus image statistics it is \val{seeds/owner/complete_dark/phase8/dino+img+char-vs-img+char/mean} (SD \val{seeds/owner/complete_dark/phase8/dino+img+char-vs-img+char/sd}, positive on \val{seeds/owner/complete_dark/phase8/dino+img+char-vs-img+char/npos}). In these small, noisy subsets form still adds to character identity, but the embeddings add nothing over image statistics.

\paragraph{Form helps most on short inscriptions.}
On the \val{seeds/owner/all/phase8/len1/share}\% of test vessels with a single glyph, fusion adds \val{seeds/owner/all/phase8/len1/dino+char-vs-char/mean} points over the lexicon (\val{seeds/owner/dark/phase8/len1/dino+char-vs-char/mean} within rubbings; image statistics \val{seeds/owner/all/phase8/len1/img+char-vs-char/mean}). The gain shrinks as inscriptions get longer (Appendix~\ref{app:errors}), as expected when Eq.~\ref{eq:fusion} counts the shared hand and medium of an inscription once per glyph.
Down-weighting the glyph term (the tuned variant of \S\ref{sec:method}) recovers part of this loss: the gain over character identity becomes \val{seeds/owner/all/phase8/dino+char_w-vs-char/mean} (positive on \val{seeds/owner/all/phase8/dino+char_w-vs-char/npos}) and \val{seeds/owner/all/phase8/lenge6/dino+char_w-vs-char/mean} on vessels with six or more glyphs. Within rubbings, with both sides reweighted, DINOv2 adds \val{seeds/owner/dark/phase8/dino+img+char_w-vs-img+char_w/mean} over character identity plus image statistics (SD \val{seeds/owner/dark/phase8/dino+img+char_w-vs-img+char_w/sd}, positive on \val{seeds/owner/dark/phase8/dino+img+char_w-vs-img+char_w/npos}), against \val{seeds/owner/dark/phase8/dino+img+char-vs-img+char/mean} unweighted. The selected glyph weight (median $\lambda{=}\val{seeds/owner/dark/phase8/dino+img+char_w/lam_med}$) is the grid minimum, so the extra gain comes from tempering an overconfident probe (Limitations).
Most errors fall between adjacent periods (Appendix Figure~\ref{fig:confusion}).

%% file: tables/tab_main.tex
\begin{tabular}{lrrrrrrrrr}
\toprule
 & \multicolumn{7}{c}{8 periods} & \multicolumn{2}{c}{4 dynasties} \\
\cmidrule(lr){2-8}\cmidrule(lr){9-10}
 & Glyph & Vessel & SD & F1 & $\pm$1 & MAE & Unseen & Vessel & MAE \\
\midrule
Majority class & 23.0 & 38.2 & {\scriptsize 1.1} & 6.9 & 61.4 & 1.73 & 12.6 & 44.4 & 0.65 \\
Character identity (CharID) & 48.1 & 61.5 & {\scriptsize 2.0} & 49.5 & 83.6 & 0.74 & 12.6 & 77.3 & 0.27 \\
Bag of characters (BoC) & 38.5 & 61.3 & {\scriptsize 2.5} & 46.9 & 83.5 & 0.84 & 6.3 & 76.4 & 0.30 \\
\multicolumn{10}{l}{\textit{Image statistics only (medium control)}} \\
\quad Probe & 30.7 & 38.9 & {\scriptsize 1.9} & 25.0 & 66.5 & 1.45 & 22.4 & 52.5 & 0.62 \\
\quad Probe + CharID & 50.6 & 63.9 & {\scriptsize 1.3} & 51.3 & 85.0 & 0.68 & 22.4 & 78.3 & 0.26 \\
\quad Probe + BoC & \textbf{57.7} & 63.4 & {\scriptsize 2.0} & 49.4 & 84.8 & 0.76 & 33.2 & 76.8 & 0.30 \\
\quad Probe, shuffled labels & 22.1 & 21.8 & {\scriptsize 2.0} & 9.0 & 62.5 & 1.57 & 12.4 & 43.8 & 0.66 \\
\multicolumn{10}{l}{\textit{DINOv2-base}} \\
\quad Probe & 40.1 & 52.5 & {\scriptsize 1.6} & 38.8 & 81.8 & 0.85 & 32.8 & 69.8 & 0.36 \\
\quad Probe + CharID & 53.0 & 66.9 & {\scriptsize 1.6} & 51.5 & \textbf{89.8} & 0.53 & 32.8 & \textbf{80.8} & \textbf{0.22} \\
\quad Probe + BoC & 53.9 & 65.3 & {\scriptsize 1.2} & 49.2 & 88.9 & 0.58 & \textbf{38.1} & 79.8 & 0.24 \\
\quad Probe, shuffled labels & 18.8 & 18.7 & {\scriptsize 1.8} & 12.3 & 47.5 & 2.06 & 13.1 & 39.9 & 0.78 \\
\multicolumn{10}{l}{\textit{CLIP ViT-B/16}} \\
\quad Probe & 39.1 & 51.2 & {\scriptsize 2.1} & 37.2 & 80.6 & 0.91 & 30.8 & 68.9 & 0.37 \\
\quad Probe + CharID & 53.3 & \textbf{67.0} & {\scriptsize 1.9} & \textbf{53.2} & 89.6 & \textbf{0.53} & 30.8 & 80.8 & 0.22 \\
\quad Probe + BoC & 55.4 & 65.4 & {\scriptsize 1.7} & 51.3 & 88.5 & 0.61 & 36.5 & 79.7 & 0.24 \\
\quad Probe, shuffled labels & 19.2 & 19.6 & {\scriptsize 1.6} & 11.8 & 49.6 & 1.95 & 13.9 & 40.0 & 0.75 \\
\bottomrule
\end{tabular}

%% file: tables/tab_medium.tex
\begin{tabular}{lrrlrrr}
\toprule
Lexicon & Base & +Glyph & $\Delta\pm$SD & $>$0 & $\Delta$MAE & $\Delta_{4}$ \\
\midrule
\multicolumn{7}{l}{\textit{All images}} \\
\quad CharID & 61.5 & 66.9 & +5.4{\scriptsize $\pm$2.0} & 10/10 & \ensuremath{-}0.21 & +3.5 \\
\quad BoC & 61.3 & 65.3 & +4.0{\scriptsize $\pm$2.2} & 10/10 & \ensuremath{-}0.26 & +3.4 \\
\quad CharID+img. & 63.9 & 66.7 & +2.8{\scriptsize $\pm$0.8} & 10/10 & \ensuremath{-}0.15 & +1.8 \\
\quad BoC+img. & 63.4 & 64.9 & +1.6{\scriptsize $\pm$1.8} & 7/10 & \ensuremath{-}0.17 & +2.0 \\
\multicolumn{7}{l}{\textit{Rubbings}} \\
\quad CharID & 57.0 & 61.6 & +4.6{\scriptsize $\pm$1.8} & 10/10 & \ensuremath{-}0.15 & +4.0 \\
\quad BoC & 56.2 & 60.1 & +3.8{\scriptsize $\pm$2.5} & 10/10 & \ensuremath{-}0.25 & +3.9 \\
\quad CharID+img. & 61.0 & 61.8 & +0.8{\scriptsize $\pm$2.1} & 6/10 & \ensuremath{-}0.07 & +1.5 \\
\quad BoC+img. & 58.3 & 60.4 & +2.1{\scriptsize $\pm$2.3} & 8/10 & \ensuremath{-}0.17 & +1.4 \\
\multicolumn{7}{l}{\textit{Tracings}} \\
\quad CharID & 61.9 & 58.0 & \ensuremath{-}3.9{\scriptsize $\pm$2.2} & 0/10 & \ensuremath{-}0.02 & \ensuremath{-}1.5 \\
\quad BoC & 59.5 & 57.9 & \ensuremath{-}1.6{\scriptsize $\pm$2.2} & 2/10 & \ensuremath{-}0.10 & \ensuremath{-}0.5 \\
\quad CharID+img. & 62.7 & 58.0 & \ensuremath{-}4.7{\scriptsize $\pm$2.5} & 0/10 & +0.05 & \ensuremath{-}3.7 \\
\quad BoC+img. & 60.2 & 58.6 & \ensuremath{-}1.5{\scriptsize $\pm$2.2} & 3/10 & \ensuremath{-}0.07 & \ensuremath{-}1.1 \\
\multicolumn{7}{l}{\textit{Polarity-normalised}} \\
\quad CharID & 61.5 & 67.1 & +5.6{\scriptsize $\pm$1.7} & 10/10 & \ensuremath{-}0.21 & +3.5 \\
\quad BoC & 61.3 & 65.1 & +3.8{\scriptsize $\pm$2.1} & 10/10 & \ensuremath{-}0.26 & +3.9 \\
\quad CharID+img. & 63.9 & 66.4 & +2.5{\scriptsize $\pm$1.2} & 10/10 & \ensuremath{-}0.14 & +1.8 \\
\quad BoC+img. & 63.4 & 64.7 & +1.3{\scriptsize $\pm$2.0} & 8/10 & \ensuremath{-}0.17 & +2.6 \\
\multicolumn{7}{l}{\textit{Uncapped}} \\
\quad CharID & 37.2 & 43.2 & +6.0{\scriptsize $\pm$3.8} & 9/10 & \ensuremath{-}0.30 & +4.2 \\
\quad BoC & 39.2 & 42.2 & +3.0{\scriptsize $\pm$3.2} & 7/10 & \ensuremath{-}0.40 & +5.7 \\
\quad CharID+img. & 42.9 & 44.0 & +1.1{\scriptsize $\pm$4.4} & 6/10 & \ensuremath{-}0.20 & +1.9 \\
\quad BoC+img. & 43.6 & 43.2 & \ensuremath{-}0.4{\scriptsize $\pm$3.0} & 4/10 & \ensuremath{-}0.25 & +2.1 \\
\multicolumn{7}{l}{\textit{Uncapped, rubbings}} \\
\quad CharID & 33.4 & 39.1 & +5.7{\scriptsize $\pm$5.0} & 8/10 & \ensuremath{-}0.32 & +4.7 \\
\quad BoC & 35.6 & 39.0 & +3.4{\scriptsize $\pm$5.1} & 7/10 & \ensuremath{-}0.44 & +3.5 \\
\quad CharID+img. & 40.9 & 40.2 & \ensuremath{-}0.7{\scriptsize $\pm$5.9} & 5/10 & \ensuremath{-}0.17 & 0.0 \\
\quad BoC+img. & 41.4 & 40.0 & \ensuremath{-}1.4{\scriptsize $\pm$6.4} & 4/10 & \ensuremath{-}0.20 & +0.3 \\
\bottomrule
\end{tabular}

%% file: sections/rq2_drift.tex
\section{How Does Glyph Form Change over Time?}
\label{sec:drift}

\begin{figure*}[t]
\centering
\includegraphics[width=0.78\textwidth]{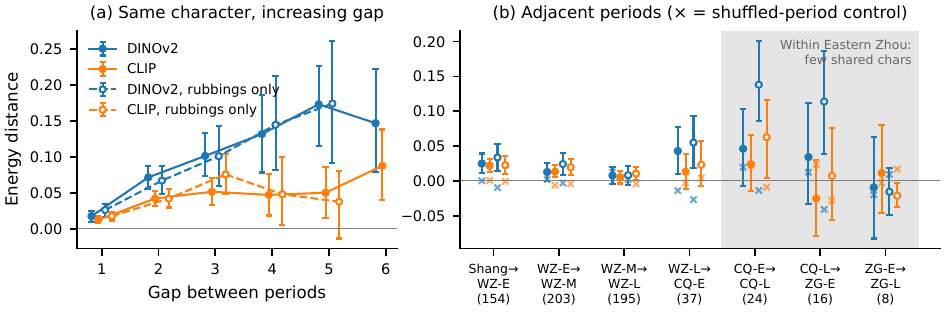}
\caption{Energy distance between the forms of one character in two periods (\S\ref{sec:drift-method}), 95\% bootstrap CIs over characters.
(a) Mean over (character, period pair) combinations at a given gap (gaps with fewer than 10 omitted). Solid: all images; dashed: rubbings only.
(b) Adjacent periods. Brackets: shared characters. $\times$: periods shuffled within each character. Shaded: Eastern Zhou transitions, where few characters are shared.}
\label{fig:drift}
\end{figure*}

A descriptive question remains: how far apart are the forms of one character in two periods, and how does that distance grow with time? We use every exactly dated glyph (\S\ref{sec:drift-method}).

\paragraph{Forms drift apart with time.}
For DINOv2, the distance between a character's forms in two periods grows steadily with the gap (Figure~\ref{fig:drift}a), from \val{dino/lag/1/ed} [\val{dino/lag/1/lo}, \val{dino/lag/1/hi}] for adjacent periods to \val{dino/lag/5/ed} [\val{dino/lag/5/lo}, \val{dino/lag/5/hi}] five periods apart. CLIP rises over the first two gaps (\val{clip/lag/1/ed}, \val{clip/lag/2/ed}) and then levels off (\val{clip/lag/5/ed} at five). With shuffled periods the distance stays near zero (Figure~\ref{fig:drift}b).
Raw distances between pairs of glyphs follow the same order (Appendix Table~\ref{tab:levels}): closest on the same vessel (\val{dino/lvl/same_vessel/d}), then on different vessels of the same period (\val{dino/lvl/same_phase/d}), then one, two and three periods apart (\val{dino/lvl/lag1/d}, \val{dino/lvl/lag2/d}, \val{dino/lvl/lag3/d}).
This is why form adds only a few points to exact-period dating: moving to another vessel of the same period increases the distance far more than moving one period on does.
Our gaps count periods, not years: the Zhou sub-periods each span roughly 80 to 100 years (\citealp[p.~88]{xszdgc2000}; \citealp[p.~4]{wang1999xizhou}), while inscribed Shang bronzes come almost entirely from the longer Anyang period (1300--1046\,BCE; \citealp[pp.~60--61]{xszdgc2000}), so we do not convert drift to a rate.
The trend is not a medium artefact. Restricted to rubbings (dashed in Figure~\ref{fig:drift}a), the DINOv2 distance grows from \val{dino-dark/lag/1/ed} at a gap of one to \val{dino-dark/lag/5/ed} at five, and CLIP from \val{clip-dark/lag/1/ed} to \val{clip-dark/lag/3/ed} over the first three gaps, beyond which the estimates rest on \val{dino-dark/lag/4/n} or fewer character pairs.

\paragraph{Change is uneven.}
Of the four transitions from Shang to early Chunqiu, each sharing at least \val{dino/adj/WZL-CQE/n} characters, the DINOv2 distance is largest at the two dynastic boundaries, Shang\,$\to$\,WZ-E (\val{dino/adj/Shang-WZE/ed} [\val{dino/adj/Shang-WZE/lo}, \val{dino/adj/Shang-WZE/hi}]) and WZ-L\,$\to$\,CQ-E (\val{dino/adj/WZL-CQE/ed} [\val{dino/adj/WZL-CQE/lo}, \val{dino/adj/WZL-CQE/hi}]), and smallest, with a CI that includes zero, between WZ-M and WZ-L (\val{dino/adj/WZM-WZL/ed} [\val{dino/adj/WZM-WZL/lo}, \val{dino/adj/WZM-WZL/hi}]).
Rubbings alone give the same order; CLIP agrees on the largest and smallest steps but finds no peak at WZ-L\,$\to$\,CQ-E (\val{clip/adj/WZL-CQE/ed}), so we read this as a tendency rather than a ranking. Within Eastern Zhou, at most \val{dino/adj/CQE-CQL/n} characters are shared per transition, too few to interpret.
The 24-exemplar cap cuts frequent characters off after their earliest periods (\S\ref{sec:data}). Restricted to the \val{data/complete/chars} characters below the cap, the distance still grows from two periods on (\val{dino-complete/lag/2/ed} [\val{dino-complete/lag/2/lo}, \val{dino-complete/lag/2/hi}] at two, \val{dino-complete/lag/5/ed} at five), but for adjacent periods it cannot be told apart from zero (\val{dino-complete/lag/1/ed} [\val{dino-complete/lag/1/lo}, \val{dino-complete/lag/1/hi}]); the adjacent-period drift and the ranking above rest mainly on frequent characters.

The standard account has Western Zhou script change most from Kings Gong and Yi on, as heavy strokes thin out and solid blobs give way to lines \citep[ch.~4]{qiu1988wenzixue}. Gong and Yi close WZ-M in our scheme, so this predicts a large step from WZ-M to WZ-L; we measure our smallest. The change may lie in stroke detail lost at thumbnail resolution, in layout, which a single-glyph measure cannot see (\citealp[p.~55]{zhang1981biaoji}; \citealp[p.~121]{shaughnessy1991sources}), or be spread across the period \citep[p.~53]{zhang1981biaoji}; a test would need glyphs dated by reign.

\paragraph{Marker characters: a sanity check.}
The aggregate curve is not driven by a few characters. Of \val{dino/chars/n} characters tested (\S\ref{sec:drift-method}), \val{dino/chars/nraw} have a permutation $p<0.05$ against about \val{dino/chars/nexp} expected by chance, and two pass FDR correction: \zh{\val{dino/marker1/char}} and \zh{\val{dino/marker2/char}} ($q=\val{dino/marker1/q}$; Appendix~\ref{app:markers}). CLIP ranks the same two among its strongest but passes none after correction, and within rubbings none passes. One candidate strong on all images, \zh{\val{dino/marker6/char}}, has $p=\val{dino/marker6/p-dino-dark}$ within rubbings; it contrasts Shang, the most often traced period, with early Western Zhou, so its signal is probably the medium.
We do not claim the two as paleographic findings; whether their differences match known changes is for specialists to judge, using compilations that order each character's forms by vessel \citep{rong1985jinwenbian}.

%% file: sections/conclusion.tex
\section{Conclusion}
\label{sec:conclusion}

Does the form of a glyph date a bronze inscription beyond what its characters already say? Modestly, and only where the image records the cast strokes. Within rubbings a few points survive over character identity across splits, but most of them are matched by the glyph's width, height and aspect ratio: the dating signal in form is real but coarse, and what frozen embeddings add beyond it at thumbnail resolution is small and not stable. Glyph forms do drift over time, and the drift survives the medium control, but most variation in form lies between vessels of one period.

Four lessons follow for image-based work on historical scripts: the lexicon is the baseline to beat, the medium is the confound to control, a probe on image statistics is the floor that deep features must clear, and the owner is the unit to split by.
Our setup is a lower bound; full-resolution images, encoders trained on glyphs, and fusion that accounts for correlated evidence within an inscription are the next steps. We release embeddings, image statistics, metadata, splits and scripts so that they can be tested against the same controls.

%% file: sections/limitations.tex
\section*{Limitations}
\label{sec:limitations}

\paragraph{Circularity of the labels.}
Vessel dates in the database come from specialists. They weigh vessel shape, decoration, content and script, so a date may already rest in part on the glyph forms we probe. A probe could then succeed by reproducing the specialists' criteria, and a drift curve could simply restate them.
Our lexical baselines limit the risk only in part. They show what form adds beyond the text, not whether the labels themselves were set by form.
The risk differs between boundaries. Dynasty assignments are anchored by historical events and, for excavated vessels, by context. Sub-period dates within Western Zhou, by contrast, are set from several kinds of evidence at once: the persons named in the text, calendrical data, vessel shape and decoration, and calligraphy (\citealp[ch.~4]{shaughnessy1991sources}; \citealp[pp.~1--4]{wang1999xizhou}). Form adds at the dynasty level too: within rubbings \val{seeds/owner/dark/dynasty4/dino+char-vs-char/mean} points over character identity (positive on \val{seeds/owner/dark/dynasty4/dino+char-vs-char/npos} of \val{seeds/n} splits), but only \val{seeds/owner/dark/dynasty4/dino+img+char-vs-img+char/mean} over character identity plus image statistics (positive on \val{seeds/owner/dark/dynasty4/dino+img+char-vs-img+char/npos}). Its exact-period gain within a dynasty is the result most exposed to circularity.
Circularity also limits our comparison with paleography: the agreement between the taller glyphs we measure and the paleographic descriptions (\S\ref{sec:dating}) is not independent confirmation, since the descriptions and the dates come from the same scholarly tradition. Our results show that form predicts the specialists' dates; they do not show that form alone suffices to date a vessel.
A cleaner test would restrict evaluation to standard vessels dated independently of script, by a king's name or a datable event. Such vessels are few, and their inscriptions long and lexically distinctive, so this test needs full-resolution images rather than the capped thumbnails we have; we leave it for future work.

\paragraph{Thumbnails.}
Our database stores only thumbnails of about 128\,px, so fine stroke detail is lost. It keeps only the first 24 exemplars of each character in chronological order (\S\ref{sec:data}). This has three consequences.
Whether a character is frequent becomes a cue to an early date, one that the lexical baseline and the probes can both exploit. Test inscriptions are much shorter than real ones (median \val{data/test/median_glyphs} glyphs), most of all in late periods, so long inscriptions, where the lexicon is strongest, are under-represented. And late periods share few characters with their neighbours, which leaves the Eastern Zhou drift estimates and the regional analysis without data.
The uncapped-character analyses in \S\ref{sec:dating} and \S\ref{sec:drift} remove the first problem but not the others. Rerunning the protocol on full-resolution images is the most direct next step.

\paragraph{Owner grouping and split variance.}
Our owner stems are a heuristic over vessel names. They miss an owner named in two ways, such as \zh{裘衛} and \zh{衛}, and they cannot see shared workshops or scribes. Some vessels from one hand may therefore still fall on both sides of the split. Such leakage would inflate the glyph daters, through a shared hand, and the lexical baseline, through a shared text; the name-level split in \S\ref{sec:dating} shows that the second effect is the larger.
Results also vary with the split. Over \val{seeds/n} owner-level splits, the rubbing gain ranges from \val{seeds/owner/dark/phase8/dino+char-vs-char/min} to \val{seeds/owner/dark/phase8/dino+char-vs-char/max} points (Appendix Table~\ref{tab:seeds}). The splits share one pool of vessels, so their spread is not a confidence interval, and the bootstrap intervals on a single split (Appendix~\ref{app:seeds}) understate the uncertainty.

\paragraph{Medium and other nuisance factors.}
Our controls remove the rubbing/tracing split, but not every property of the documentation. Within one medium, image quality, publication source, corrosion and crop geometry can still vary with period. The 8-dimensional image-statistics control captures only a few of these, and it cuts both ways: it removes nuisance variation, but a glyph's proportions are also part of its form, so a gain that this control removes is not thereby shown to be an artefact. We report the gain with and without it for that reason, and even the stroke-orientation control (Appendix~\ref{app:hog}) cannot fully separate stroke shape from glyph layout at thumbnail resolution.
The subset analyses also leave fewer test vessels, which widens the intervals. The tracing subset is the weakest: most of its test vessels carry a single glyph, and one period dominates it.

\paragraph{Fusion and the lexical baseline.}
Our fusion rule treats a vessel's glyphs as independent; reweighting the glyph term by inscription length on training vessels (\S\ref{sec:method}) is a crude correction for this.
The tuning is not fully symmetric. Each model and its baseline get the same grid, chosen inside each split, but character identity is never reweighted, so a gain over unweighted character identity partly reflects calibration. Within rubbings the selected glyph weight lies at the lower edge of the grid, so a finer grid could change the tuned gains. The probes keep $C{=}1$ except HOG, whose $C$ is tuned (Appendix~\ref{app:hog}); its comparison with DINOv2 therefore sets one kind of tuning against another. We have not run the tuned fusion on the uncapped subsets, where the unweighted gain over image statistics is absent. Our lexical baselines see only which characters occur. A text dater that reads the transcription in order, with its formulae and names \citep{hua2025bird}, might absorb more of what form adds than a bag of characters, which ignores order. We have not tested a learned fusion of form and text.

\paragraph{Encoders.}
We use two general-purpose encoders, frozen and read out with linear probes. A model trained on ancient Chinese glyphs, or a fine-tuned one, might extract more period information. Our numbers are therefore a lower bound on what form can reveal, not an estimate of it.

\paragraph{Periods and coverage.}
The eight periods are a convention, and specialists disagree on some boundaries and on individual vessels. Eastern Zhou is sparse in this release: few characters are attested often enough in consecutive late periods for the drift analysis. The late-period results in \S\ref{sec:drift} are therefore the least certain.

\paragraph{Regional variation.}
After the fall of Western Zhou, writing diverged between the states. Warring States scripts are conventionally divided into five regional groups: Qi, Yan, Jin, Chu and Qin \citep[p.~93]{he2017zhanguo}. The division goes back to \citet{li1959timing}, who distinguished six, with the Zhou royal domain (\zh{兩周}) as a group of its own; it was later merged into Jin (\zh{三晉}). A dater that ignores region may confuse it with period.
We tagged vessels whose names contain a state or ruler's title (\val{data/region/glyphs} glyphs, \val{data/region/pct}\%). But only \val{dino/region/CQ/n} characters in Chunqiu and \val{dino/region/ZG/n} in Zhanguo occur on at least two vessels on each side of a Chu-group versus other-states contrast, too few to test. Our Eastern Zhou results therefore average over regions. This matters for glyph proportions too. \citet[p.~63]{zhang1981biaoji} calls the early Zhanguo script of Jin and Yan vessels square (\zh{晉器、燕器文字方正}), and the narrow forms noted by \citet[p.~53]{qiu2013wenzixue} belong to a decorative trend (\zh{美術化}) in only some eastern and southern states. The taller glyphs we measure for late Chunqiu and early Zhanguo need not hold in every state, and the paleographic descriptions are qualitative, so they support the direction of our measurement but not its size.

\paragraph{What the distances measure.}
Energy distance in an embedding space is not a paleographic measure. It shows that forms differ, but not how they differ, and a difference may reflect execution or preservation rather than script. The marker characters are candidates for expert inspection, not findings in themselves.

%% file: sections/ethics.tex
\section*{Ethics Statement}
\label{sec:ethics}

\paragraph{Data.}
Every glyph image in our database is a crop from a rubbing or hand tracing published in the \emph{Jicheng} \citep{jicheng}. The rights to that material belong to the \emph{Jicheng}'s compilers and publisher, so we use the images for non-commercial research only and do not redistribute them. We release metadata, scripts, and derived features (frozen DINOv2 and CLIP embeddings, eight image statistics and probe outputs per glyph). These are 768-, 512- and 8-dimensional vectors from which the 128\,px thumbnails cannot be reconstructed, so they do not reproduce the \emph{Jicheng}'s images. Each record keeps the database's image identifier and the vessel name, so every glyph can be traced to its vessel in the \emph{Jicheng}.
The data contain no information about living people.

\paragraph{Intended use.}
Our models are a probe of what glyph form reveals about date. They are not a dating tool. Their accuracy is moderate, and part of it comes from how an image was documented (\S\ref{sec:medium}).
Dates of bronzes carry weight in scholarship and in the antiquities market. A model like ours must not be used to authenticate an object, or to lend a date to an object of unknown provenance.
When the model is used to support scholarship, its output should be treated as one piece of evidence for a specialist to weigh.

\paragraph{Compute.}
All probes and analyses run on a CPU in minutes. Encoding all images takes about eight CPU hours per encoder.

\paragraph{Use of AI assistants.}
We used an AI coding assistant to write and debug analysis scripts and to edit the prose for clarity. The authors designed the study, ran every script, checked the outputs, and verified every claim and citation in the paper.

%% file: sections/appendix.tex
\section{Period Labels}
\label{app:periods}
Table~\ref{tab:periods} lists every date string in the database and the label we derive from it. Middle Chunqiu and middle Zhanguo become intervals over their two neighbours (\S\ref{sec:data}). Interval labels are used only to train the ordinal probe. Glyph and vessel counts cover the whole release, before the split.

\begin{table}[h]
\centering\small
\setlength{\tabcolsep}{3pt}
\input{tables/tab_periods}
\caption{Date strings and derived labels (8 periods). $^\ast$: the string names middle Chunqiu or middle Zhanguo, which is widened to its two neighbours.}
\label{tab:periods}
\end{table}

\section{Implementation Details}
\label{app:impl}
\begin{itemize}
\item \emph{Probes.} Logistic regression in scikit-learn with $C{=}1$ and at most 3,000 iterations. Features are standardised on the training set. The ordinal probe uses the same settings for each of its $K{-}1$ binary classifiers. Its estimates of $P(y>k)$ are forced to be non-increasing in $k$ (running minimum). Class probabilities are the differences of adjacent cumulative probabilities, clipped at $10^{-9}$ and renormalised.
\item \emph{Bag of characters.} Logistic regression on raw character counts, at most 5,000 iterations. $C$ is chosen from $\{0.1, 0.3, 1, 3, 10, 30, 100\}$ by mean vessel accuracy in 5-fold cross-validation over training vessels grouped by owner, separately for each task, subset and split; the test set is not used. The choice is mostly at the top of the grid (main split, 8 periods: $C{=}\val{dino/phase8/char_bow/C}$ on all images, $\val{dino-dark/phase8/char_bow/C}$ on rubbings).
\item \emph{Intervals.} Vessel-level accuracy CIs use 1,000 bootstrap resamples of test vessels. Paired comparisons use 10,000.
\item \emph{Drift.} Energy distances use (vessel, character) mean embeddings. A character enters a period pair only if it occurs on at least two vessels in each period. Averages over characters are bootstrapped 1,000 times. The marker test uses 9,999 permutations.
\item \emph{Owner groups.} Each vessel name is reduced to an owner stem. We strip a leading regnal date (\zh{七年}, \zh{五祀}). From the end of the name we strip set numbers, part markers (\zh{蓋}, \zh{器}, \zh{殘}, \zh{方}, \zh{編}, \zh{甬}, \ldots), one vessel-type character (\zh{鼎}, \zh{簋}, \zh{卣}, \zh{鐘}, \ldots) and dedication formulae (\zh{乍}, \zh{寶}, \zh{旅}, \zh{彝}, \ldots).
Only one type character is removed, because in names such as \zh{舟爵} or \zh{大盂鼎} the preceding character is the owner or a clan sign. A one-character owner with a size prefix also yields the bare owner, so that \zh{大盂鼎} and \zh{小盂鼎} meet. Alternative names given in parentheses are stemmed in the same way.
Vessels that share any stem are merged by union--find. Stems made only of illegible-character placeholders are ignored.
The result is \val{data/groups} groups over \val{data/names} vessel names. \val{data/groups/multi} groups join two or more names (\val{data/groups/multi_names} names in all); the largest, the bell set of Marquis Yi of Zeng (\zh{曾侯乙}), has \val{data/groups/largest}.
Groups are stratified by the majority period of their exactly dated glyphs. Whole groups are drawn into the test set until it holds 20\% of each stratum's vessels.
\item \emph{Encoders.} \texttt{facebook/dinov2-base} and \texttt{openai/clip-vit-base-patch16} from the Hugging Face Hub, run in inference mode on CPU.
\item \emph{Software.} Python 3.11, PyTorch 2.14, Transformers 5.17, scikit-learn 1.9, NumPy 2.3, SciPy 1.17, OpenCV 4.10 (HOG).
\item \emph{Seeds.} All random procedures use seed 0, except the split-stability check (Appendix~\ref{app:seeds}), which redraws the split with \val{seeds/n} seeds starting from 0.
\end{itemize}

\section{Split Stability}
\label{app:seeds}
Table~\ref{tab:seeds} redraws the train/test split with \val{seeds/n} seeds, under owner grouping (\S\ref{sec:data}) and under grouping by vessel name only. For each split, it retrains the softmax probes and both lexical baselines within each test set and compares them on the same vessels. The main text reports means over the owner-grouped splits. Tables~\ref{tab:main_s0} and~\ref{tab:medium_s0} give the split of seed 0 alone, with 95\% bootstrap intervals; on this split the gains from form are mostly larger than the means over splits (Table~\ref{tab:seeds}), so a single split would overstate them.

\begin{table*}[t]
\centering\footnotesize
\setlength{\tabcolsep}{4pt}
\input{tables/tab_main_s0}
\caption{Table~\ref{tab:main} on the split of seed 0 alone, with a 95\% bootstrap CI over test vessels for vessel accuracy. Bold: best in column.}
\label{tab:main_s0}
\end{table*}

\begin{table}[t]
\centering\footnotesize
\setlength{\tabcolsep}{1.3pt}
\input{tables/tab_medium_s0}
\caption{Table~\ref{tab:medium} on the split of seed 0 alone. $\Delta$: paired difference with 95\% bootstrap CI. Test vessels: \val{dino/phase8/char_prior/vessel/n} (all images), \val{dino-dark/phase8/char_prior/vessel/n} (rubbings), \val{dino-light/phase8/char_prior/vessel/n} (tracings), \val{dino-complete/phase8/char_prior/vessel/n} (uncapped) and \val{dino-complete-dark/phase8/char_prior/vessel/n} (uncapped rubbings).}
\label{tab:medium_s0}
\end{table}

\begin{table*}[t]
\centering\scriptsize
\setlength{\tabcolsep}{2pt}
\input{tables/tab_seeds}
\caption{Vessel accuracy of the two lexical baselines (\emph{CharID}: character identity; \emph{BoC}: bag of characters; \%, 8 periods) and gains in points, as mean{\scriptsize $\pm$SD} over \val{seeds/n} random splits. \emph{Img.\ vs.\ CharID}: image statistics + CharID against CharID. \emph{vs.\ CharID+img}: glyph + image statistics + CharID against image statistics + CharID. In parentheses: number of splits on which the gain is positive.
\emph{Uncapped}: only characters below the 24-exemplar cap.
Name grouping keeps vessels of one name together but lets vessels of one owner fall on both sides.}
\label{tab:seeds}
\end{table*}

Table~\ref{tab:imgsplit} splits the eight image statistics into their three geometric components (width, height, log aspect ratio) and four intensity components (border, centre and global mean, standard deviation; the tracing flag is constant within rubbings) and repeats the comparison over the same \val{seeds/n} owner-level splits.

\begin{table*}[t]
\centering\small
\setlength{\tabcolsep}{4pt}
\input{tables/tab_imgsplit}
\caption{Gain in vessel accuracy (points, 8 periods) from adding image statistics to character identity (\emph{CharID}), and from adding the DINOv2 probe on top of CharID plus those statistics, as mean{\scriptsize $\pm$SD} over \val{seeds/n} owner-level splits; in parentheses the number of splits with a positive gain.}
\label{tab:imgsplit}
\end{table*}

\subsection*{A Stroke-Orientation Control}
\label{app:hog}
To test whether a feature built to see strokes finds more than the frozen encoders, we compute histograms of oriented gradients (HOG): each glyph is preprocessed as in the polarity-normalised encoding, resized to 96$\times$96\,px and described by 12\,px cells, 2$\times$2-cell blocks and 9 unsigned orientations (1,764 dimensions). Unsigned gradients ignore polarity, and block normalisation removes overall ink density, so the descriptor mainly records where strokes run and in which direction. At $C{=}1$ the probe overfits and its overconfident evidence outvotes character identity, so for HOG alone we choose $C \in \{10^{-5},\dots,1\}$ by 3-fold cross-validation over training owners, maximising the vessel accuracy of HOG + CharID; the encoders keep $C{=}1$.
Table~\ref{tab:hog} gives the results. Alone, HOG is weak: it beats the majority class within rubbings (\val{seeds/owner/dark/phase8/hog/acc}\% against \val{seeds/owner/dark/phase8/majority/acc}\%) but stays far below character identity, and its unseen-character accuracy (\val{seeds/owner/dark/phase8/hog/unseen_acc}\%) is close to the majority glyph label (\val{seeds/owner/dark/phase8/majority_glyph/unseen_acc}\%). Fused, it adds to every lexical baseline. Within rubbings it adds more over character identity plus image statistics than DINOv2 at weight 1 (\val{seeds/owner/dark/phase8/hog+img+char-vs-img+char/mean} against \val{seeds/owner/dark/phase8/dino+img+char-vs-img+char/mean}), but less than DINOv2 with its fusion weight tuned (\val{seeds/owner/dark/phase8/dino+img+char_w-vs-img+char_w/mean}). Both corrections temper an overconfident probe, by different means, so neither comparison is fully symmetric.
What HOG captures is not necessarily stroke style. Its near-majority accuracy on unseen characters argues against a global property of the image, such as contrast, noise or the rubbing technique, which would carry over to characters not seen in training; its signal is specific to each character. But a character cropped or rubbed differently in different periods would pass this test too, and HOG cells also register where the glyph ends inside its padded square, so part of the gain may be layout or documentation rather than stroke shape.

\begin{table*}[t]
\centering\small
\setlength{\tabcolsep}{4pt}
\input{tables/tab_hog}
\caption{HOG stroke-orientation probe, mean over \val{seeds/n} owner-level splits (8 periods). \emph{Vessel}: vessel accuracy of the probe alone (\%); \emph{Unseen}: its glyph accuracy on characters absent from training; $C$: the regularisation most often selected. Other columns: gain in vessel accuracy (points) from adding HOG to the named baseline, mean{\scriptsize $\pm$SD} and in parentheses the number of splits with a positive gain; the last column compares HOG + CharID with DINOv2 + CharID. Every model is retrained and retested on each subset.}
\label{tab:hog}
\end{table*}

\section{Full Probe Grid}
\label{app:grid}
Table~\ref{tab:grid} reports every probe configuration for both encoders on the split of seed 0.
\emph{Interval labels do not help.} The ordinal probe \citep{frank2001ordinal} can use the interval labels of \S\ref{sec:data}: it consists of $K{-}1$ binary classifiers for $y>k$, where a glyph labelled $[\ell,h]$ is positive for $k<\ell$, negative for $k \geq h$, and left out otherwise. Trained on exactly dated and interval-labelled glyphs together, it dates \val{dino/phase8/ordinal/vessel/acc}\% of vessels (softmax probe: \val{dino/phase8/softmax/vessel/acc}\%), and \val{dino/phase8/ordinal+char/vessel/acc}\% after fusion (softmax: \val{dino/phase8/softmax+char/vessel/acc}\%).
\emph{Centring costs part of the gain.} Fusing the character-centred probe with character identity gives \val{dino/phase8/softmax/charcentered+char/vessel/acc}\%, between character identity alone (\val{dino/phase8/char_prior/vessel/acc}\%) and the uncentred fusion (\val{dino/phase8/softmax+char/vessel/acc}\%). For most characters, the subtracted mean rests on only a few training glyphs.

\begin{table*}[t]
\centering\small
\setlength{\tabcolsep}{4pt}
\input{tables/tab_grid}
\caption{All configurations (accuracy, \%; MAE in periods). Vessel-level results aggregate glyphs as in Eq.~\ref{eq:fusion}; ``+ CharID'' and ``+ BoC'' add the character-identity or bag-of-characters term. \emph{Majority class (glyph)}: the most frequent training-glyph label; \emph{(vessel)}: the most frequent training-vessel label. \emph{Unseen}: glyph accuracy on characters absent from training.}
\label{tab:grid}
\end{table*}

\section{Errors and Inscription Length}
\label{app:errors}
\begin{figure}[t]
\centering
\includegraphics[width=\columnwidth]{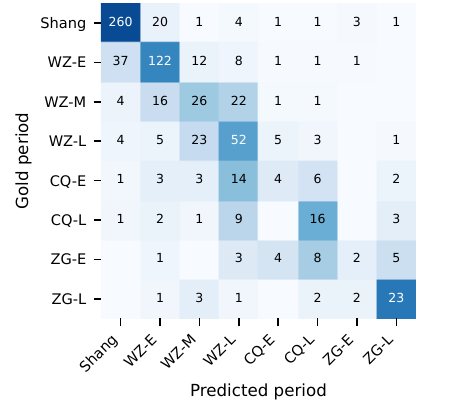}
\caption{Vessel-level confusion matrix, 8 periods, DINOv2 probe + character identity. Cells show counts; shading is row-normalised.}
\label{fig:confusion}
\end{figure}

Figure~\ref{fig:confusion} shows the vessel-level confusion matrix of the fused DINOv2 dater. Most errors fall between adjacent periods.

Table~\ref{tab:bylen} breaks the gain from fusion down by the number of test glyphs on a vessel. The gain is largest on single-glyph vessels and shrinks as inscriptions get longer; for six or more glyphs it turns negative (\val{seeds/owner/all/phase8/lenge6/dino+char-vs-char/mean}, positive on \val{seeds/owner/all/phase8/lenge6/dino+char-vs-char/npos} of \val{seeds/n} splits).
On single-glyph vessels the gain holds within rubbings for both encoders (CLIP: \val{seeds/owner/dark/phase8/len1/clip+char-vs-char/mean}), but not within tracings (\val{seeds/owner/light/phase8/len1/dino+char-vs-char/mean}). Form thus adds most where the lexicon has a single character to go on.
The decline with length fits the independence assumption behind Eq.~\ref{eq:fusion}. A long inscription gives the lexicon many clues. Summing one glyph term per character then counts the same hand and medium many times over, and this correlated evidence can outvote the lexicon.
The tuned variant (\S\ref{sec:method}) tests this reading. Cross-validation on training owners picks $\lambda<1$ on \val{seeds/owner/all/phase8/dino+char_w/nlamlt1} of \val{seeds/n} splits (median \val{seeds/owner/all/phase8/dino+char_w/lam_med}), and on vessels with six or more glyphs the gain becomes \val{seeds/owner/all/phase8/lenge6/dino+char_w-vs-char/mean} (positive on \val{seeds/owner/all/phase8/lenge6/dino+char_w-vs-char/npos}; DINO$_w$ in Table~\ref{tab:bylen}).
Within tracings, where the unweighted fusion loses \val{seeds/owner/light/phase8/dino+char-vs-char/mean} points, the selected $\lambda$ is \val{seeds/owner/light/phase8/dino+char_w/lam_med} on every split and the reweighted fusion gains \val{seeds/owner/light/phase8/dino+char_w-vs-char/mean} (positive on \val{seeds/owner/light/phase8/dino+char_w-vs-char/npos}); against reweighted image statistics it adds \val{seeds/owner/light/phase8/dino+img+char_w-vs-img+char_w/mean} (positive on \val{seeds/owner/light/phase8/dino+img+char_w-vs-img+char_w/npos}). The tracing probe is thus overconfident rather than uninformative, and the loss on tracings in Table~\ref{tab:medium} is mostly one of calibration.

\begin{figure*}[t]
\centering
\includegraphics[width=\textwidth]{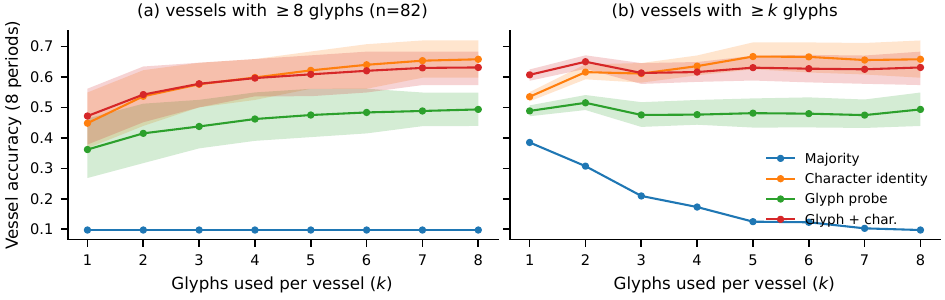}
\caption{Vessel accuracy when only $k$ randomly chosen glyphs of each vessel are used (200 random orders; bands: 95\% range over orders). (a) The same vessels at every $k$: those with at least eight test glyphs. (b) All vessels with at least $k$ glyphs, so the set shrinks as $k$ grows.}
\label{fig:kcurve}
\end{figure*}

Figure~\ref{fig:kcurve} varies the number of glyphs used per vessel. On vessels with at least eight test glyphs (panel a), character identity overtakes fusion from $k{=}2$ onwards. This agrees with Table~\ref{tab:bylen}.

\begin{table*}[t]
\centering\small
\setlength{\tabcolsep}{4pt}
\input{tables/tab_bylen}
\caption{Vessel accuracy of character identity (\emph{Char.}, \%, 8 periods) and the gain from fusing it with a glyph probe ($\Delta$, points), by number of test glyphs on the vessel; mean over \val{seeds/n} owner-level splits, in parentheses the number of splits with a positive gain.
\emph{DINOv2}, \emph{CLIP}, \emph{Img.}: probe trained on all images; DINO$_w$: glyph term reweighted as in \S\ref{sec:method}.
\emph{Rub.}, \emph{Trac.}: DINOv2, retrained and retested on rubbings or tracings only; vessels are bucketed by their glyphs in that medium.
$n$ (mean test vessels per split) and \emph{Char.} refer to all images.}
\label{tab:bylen}
\end{table*}

\section{Distance Levels}
\label{app:levels}
Table~\ref{tab:levels} works at the level of individual glyphs, with no vessel averaging and no energy statistic. For every character, it takes all pairs of its exactly dated glyphs and groups them by how the two glyphs are related. It then reports the mean Euclidean distance between their L2-normalised embeddings, averaged over characters.
The ordering matches \S\ref{sec:drift}.
Glyphs from the same vessel are closest, which reflects a shared hand and a shared medium; the distance then grows with the gap between periods.

\begin{table}[h]
\centering\small
\setlength{\tabcolsep}{2pt}
\input{tables/tab_levels}
\caption{Mean Euclidean distance between two glyphs of the same character, by how the two are related (95\% bootstrap CI over characters). \emph{Same period}: different vessels of one period. \emph{Chars}: characters with at least one such pair (DINOv2).}
\label{tab:levels}
\end{table}

\section{Marker Characters}
\label{app:markers}
\begin{figure*}[t]
\centering
\includegraphics[width=\textwidth]{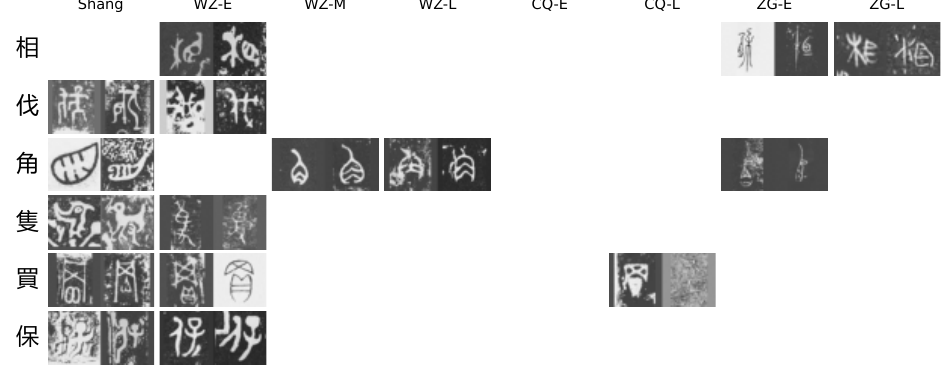}
\caption{The six characters with the lowest permutation $p$ (DINOv2, all images), with two randomly chosen vessels per period. Empty cells: fewer than two vessels. Light-ground images are tracings. Only the first two rows pass FDR correction.}
\label{fig:markers}
\end{figure*}

Table~\ref{tab:markers} lists the ten strongest candidate markers under DINOv2 on all images. The last two columns repeat the test with CLIP and with DINOv2 on rubbings only. The rubbings-only test uses fewer vessels, so its $p$-values are weaker even when the effect is the same. Figure~\ref{fig:markers} shows glyphs of the six strongest candidates.

\begin{table*}[t]
\centering\small
\input{tables/tab_markers}
\caption{Top ten candidate marker characters (DINOv2, all images), ordered by permutation $p$-value.
\emph{Periods}: periods in which the character occurs on at least two vessels. \emph{Vessels}: vessels in those periods.
$\Delta d$: mean distance between vessels of different periods minus mean distance between vessels of the same period.
$q$: Benjamini--Hochberg adjusted $p$ over all \val{dino/chars/n} characters tested; with 9,999 permutations the smallest attainable $p$ is $10^{-4}$.
$p_\text{CLIP}$, $p_\text{rub}$: the same test with CLIP, and with DINOv2 on rubbings only.
Bold: $q<0.05$.}
\label{tab:markers}
\end{table*}

%% file: tables/tab_periods.tex
\begin{tabular}{llrr}
\toprule
Date string & Label & Glyphs & Vessels \\
\midrule
\zh{西周早期} & WZ-E & 3,819 & 880 \\
\zh{西周中期} & WZ-M & 3,384 & 356 \\
\zh{商} & Shang & 3,211 & 1,445 \\
\zh{西周晚期} & WZ-L & 3,093 & 465 \\
\zh{春秋晚期} & CQ-L & 1,284 & 145 \\
\zh{戰國} & [ZG-E, ZG-L] & 763 & 231 \\
\zh{戰國晚期} & ZG-L & 707 & 168 \\
\zh{戰國早期} & ZG-E & 610 & 116 \\
\zh{春秋早期} & CQ-E & 592 & 151 \\
\zh{春秋} & [CQ-E, CQ-L] & 471 & 129 \\
\zh{商或西周早期} & [Shang, WZ-E] & 107 & 53 \\
\zh{西周早期或中期} & [WZ-E, WZ-M] & 72 & 28 \\
\zh{戰國中晚期} & [ZG-E, ZG-L]$^\ast$ & 55 & 13 \\
\zh{西周} & [WZ-E, WZ-L] & 53 & 37 \\
\zh{春秋中晚期} & [CQ-E, CQ-L]$^\ast$ & 51 & 4 \\
\zh{西周中晚期} & [WZ-M, WZ-L] & 44 & 13 \\
\zh{春秋中期} & [CQ-E, CQ-L]$^\ast$ & 26 & 6 \\
\zh{春秋晚期或戰國早期} & [CQ-L, ZG-E] & 23 & 5 \\
\zh{西周晚期或春秋早期} & [WZ-L, CQ-E] & 23 & 7 \\
\zh{商晚期} & Shang & 22 & 14 \\
\zh{戰國中期} & [ZG-E, ZG-L]$^\ast$ & 20 & 4 \\
\zh{西周中期或晚期} & [WZ-M, WZ-L] & 6 & 3 \\
\zh{春秋或戰國} & [CQ-E, ZG-L] & 4 & 3 \\
\zh{西周早中期} & [WZ-E, WZ-M] & 2 & 1 \\
\zh{戰國或稍晚} & [ZG-E, ZG-L] & 2 & 1 \\
\zh{春秋中期或晚期} & [CQ-E, CQ-L]$^\ast$ & 2 & 1 \\
\zh{時代不明} & excluded & 2 & 1 \\
\bottomrule
\end{tabular}

%% file: tables/tab_main_s0.tex
\begin{tabular}{lrrrrrrrrr}
\toprule
 & \multicolumn{7}{c}{8 periods} & \multicolumn{2}{c}{4 dynasties} \\
\cmidrule(lr){2-8}\cmidrule(lr){9-10}
 & Glyph & Vessel & 95\% CI & F1 & $\pm$1 & MAE & Unseen & Vessel & MAE \\
\midrule
Majority class & 23.2 & 38.5 & {\scriptsize [34.7, 42.1]} & 6.9 & 62.6 & 1.66 & 12.6 & 45.4 & 0.62 \\
Character identity (CharID) & 48.5 & 60.7 & {\scriptsize [57.5, 64.2]} & 48.1 & 83.6 & 0.70 & 12.6 & 78.0 & 0.26 \\
Bag of characters (BoC) & 38.7 & 59.5 & {\scriptsize [56.1, 62.8]} & 43.0 & 82.8 & 0.81 & 5.3 & 75.7 & 0.29 \\
\multicolumn{10}{l}{\textit{Image statistics only (medium control)}} \\
\quad Probe & 30.7 & 37.2 & {\scriptsize [33.9, 40.9]} & 23.1 & 65.1 & 1.49 & 20.3 & 50.4 & 0.64 \\
\quad Probe + CharID & 50.7 & 62.4 & {\scriptsize [59.0, 65.9]} & 48.4 & 83.9 & 0.66 & 20.3 & 77.6 & 0.26 \\
\quad Probe + BoC & \textbf{56.2} & 61.6 & {\scriptsize [58.3, 64.9]} & 45.6 & 83.1 & 0.74 & 29.0 & 76.8 & 0.29 \\
\multicolumn{10}{l}{\textit{DINOv2-base}} \\
\quad Probe & 41.2 & 54.5 & {\scriptsize [50.8, 58.2]} & 38.1 & 83.9 & 0.78 & 31.4 & 71.5 & 0.33 \\
\quad Probe + CharID & 52.7 & \textbf{66.8} & {\scriptsize [63.9, 70.0]} & 48.5 & \textbf{89.3} & \textbf{0.54} & 31.4 & \textbf{81.9} & \textbf{0.20} \\
\quad Probe + BoC & 53.7 & 64.9 & {\scriptsize [61.6, 68.3]} & 46.6 & 88.0 & 0.59 & \textbf{36.2} & 79.4 & 0.23 \\
\quad Probe, shuffled labels & 18.1 & 15.1 & {\scriptsize [12.8, 17.6]} & 8.8 & 41.8 & 2.17 & 15.5 & 41.5 & 0.73 \\
\multicolumn{10}{l}{\textit{CLIP ViT-B/16}} \\
\quad Probe & 39.2 & 50.5 & {\scriptsize [46.8, 54.2]} & 38.4 & 80.2 & 0.89 & 30.4 & 68.5 & 0.37 \\
\quad Probe + CharID & 52.8 & 64.3 & {\scriptsize [61.0, 67.6]} & \textbf{50.5} & 88.5 & 0.54 & 30.4 & 79.3 & 0.23 \\
\quad Probe + BoC & 54.3 & 62.3 & {\scriptsize [59.1, 65.6]} & 48.0 & 86.9 & 0.64 & 33.8 & 78.3 & 0.24 \\
\quad Probe, shuffled labels & 20.5 & 18.7 & {\scriptsize [15.9, 21.4]} & 10.9 & 49.7 & 1.89 & 15.0 & 43.4 & 0.65 \\
\bottomrule
\end{tabular}

%% file: tables/tab_medium_s0.tex
\begin{tabular}{lrrlrr}
\toprule
Lexicon & Base & +Glyph & $\Delta$ [95\% CI] & $\Delta$MAE & $\Delta_{4}$ \\
\midrule
\multicolumn{6}{l}{\textit{All images}} \\
\quad CharID & 60.7 & 66.8 & +6.1 {\scriptsize [2.8, 9.4]} & \ensuremath{-}0.16 & +3.9 \\
\quad BoC & 59.5 & 65.0 & +5.4 {\scriptsize [2.5, 8.5]} & \ensuremath{-}0.22 & +3.8 \\
\quad CharID+img. & 62.4 & 65.7 & +3.3 {\scriptsize [0.4, 6.3]} & \ensuremath{-}0.10 & +3.0 \\
\quad BoC+img. & 61.6 & 64.7 & +3.0 {\scriptsize [0.4, 5.7]} & \ensuremath{-}0.15 & +1.6 \\
\multicolumn{6}{l}{\textit{Rubbings}} \\
\quad CharID & 55.6 & 61.0 & +5.3 {\scriptsize [1.1, 9.4]} & \ensuremath{-}0.14 & +2.6 \\
\quad BoC & 55.8 & 59.9 & +4.0 {\scriptsize [0.0, 8.0]} & \ensuremath{-}0.24 & +6.4 \\
\quad CharID+img. & 57.0 & 60.4 & +3.4 {\scriptsize [\ensuremath{-}0.2, 7.1]} & \ensuremath{-}0.10 & +5.2 \\
\quad BoC+img. & 56.2 & 59.3 & +3.1 {\scriptsize [\ensuremath{-}0.6, 6.7]} & \ensuremath{-}0.22 & +3.2 \\
\multicolumn{6}{l}{\textit{Tracings}} \\
\quad CharID & 59.6 & 57.0 & \ensuremath{-}2.6 {\scriptsize [\ensuremath{-}7.6, 2.6]} & \ensuremath{-}0.06 & +1.3 \\
\quad BoC & 55.9 & 58.5 & +2.6 {\scriptsize [\ensuremath{-}1.6, 7.1]} & \ensuremath{-}0.18 & \ensuremath{-}0.3 \\
\quad CharID+img. & 59.3 & 57.5 & \ensuremath{-}1.8 {\scriptsize [\ensuremath{-}6.8, 3.1]} & +0.01 & \ensuremath{-}0.3 \\
\quad BoC+img. & 56.2 & 59.3 & +3.1 {\scriptsize [\ensuremath{-}1.3, 7.6]} & \ensuremath{-}0.15 & +1.3 \\
\multicolumn{6}{l}{\textit{Uncapped}} \\
\quad CharID & 41.0 & 47.3 & +6.3 {\scriptsize [1.0, 11.7]} & \ensuremath{-}0.20 & +2.7 \\
\quad BoC & 40.8 & 44.8 & +4.0 {\scriptsize [\ensuremath{-}1.8, 9.9]} & \ensuremath{-}0.36 & +3.5 \\
\quad CharID+img. & 43.3 & 48.6 & +5.3 {\scriptsize [0.2, 10.6]} & \ensuremath{-}0.19 & +4.2 \\
\quad BoC+img. & 41.8 & 46.1 & +4.3 {\scriptsize [\ensuremath{-}1.5, 9.9]} & \ensuremath{-}0.28 & +5.5 \\
\multicolumn{6}{l}{\textit{Uncapped, rubbings}} \\
\quad CharID & 35.5 & 43.0 & +7.5 {\scriptsize [1.1, 14.3]} & \ensuremath{-}0.30 & +3.5 \\
\quad BoC & 32.6 & 43.0 & +10.4 {\scriptsize [3.6, 17.2]} & \ensuremath{-}0.55 & +3.9 \\
\quad CharID+img. & 36.9 & 43.7 & +6.8 {\scriptsize [0.7, 12.9]} & \ensuremath{-}0.27 & +4.9 \\
\quad BoC+img. & 34.8 & 44.8 & +10.0 {\scriptsize [3.2, 16.9]} & \ensuremath{-}0.45 & +6.3 \\
\bottomrule
\end{tabular}

%% file: tables/tab_seeds.tex
\begin{tabular}{lrrrrrrrrr}
\toprule
 &  &  & Img. & \multicolumn{3}{c}{DINOv2} & \multicolumn{3}{c}{CLIP} \\
\cmidrule(lr){4-4}\cmidrule(lr){5-7}\cmidrule(lr){8-10}
Test set & CharID & BoC & vs.\ CharID & vs.\ CharID & vs.\ BoC & vs.\ CharID+img & vs.\ CharID & vs.\ BoC & vs.\ CharID+img \\
\midrule
\multicolumn{10}{l}{\textit{Owner grouping}} \\
\quad All images & 61.5{\scriptsize $\pm$2.0} & 61.3{\scriptsize $\pm$2.5} & +2.4{\scriptsize $\pm$1.5} (9) & +5.4{\scriptsize $\pm$2.0} (10) & +4.0{\scriptsize $\pm$2.2} (10) & +2.8{\scriptsize $\pm$0.8} (10) & +5.5{\scriptsize $\pm$2.0} (10) & +4.1{\scriptsize $\pm$1.7} (10) & +2.3{\scriptsize $\pm$1.4} (9) \\
\quad Rubbings only & 57.0{\scriptsize $\pm$2.1} & 56.2{\scriptsize $\pm$2.9} & +4.0{\scriptsize $\pm$1.8} (10) & +4.6{\scriptsize $\pm$1.8} (10) & +3.8{\scriptsize $\pm$2.5} (10) & +0.8{\scriptsize $\pm$2.1} (6) & +4.9{\scriptsize $\pm$1.3} (10) & +4.3{\scriptsize $\pm$1.9} (10) & +0.9{\scriptsize $\pm$1.2} (8) \\
\quad Tracings only & 61.9{\scriptsize $\pm$1.4} & 59.5{\scriptsize $\pm$1.8} & +0.8{\scriptsize $\pm$1.7} (7) & \ensuremath{-}3.9{\scriptsize $\pm$2.2} (0) & \ensuremath{-}1.6{\scriptsize $\pm$2.2} (2) & \ensuremath{-}4.7{\scriptsize $\pm$2.5} (0) & \ensuremath{-}2.3{\scriptsize $\pm$2.1} (1) & \ensuremath{-}0.6{\scriptsize $\pm$2.9} (6) & \ensuremath{-}2.1{\scriptsize $\pm$2.0} (1) \\
\quad Uncapped characters & 37.2{\scriptsize $\pm$2.3} & 39.2{\scriptsize $\pm$2.2} & +5.7{\scriptsize $\pm$2.8} (10) & +6.0{\scriptsize $\pm$3.8} (9) & +3.0{\scriptsize $\pm$3.2} (7) & +1.1{\scriptsize $\pm$4.4} (6) & +5.0{\scriptsize $\pm$3.2} (9) & +2.6{\scriptsize $\pm$3.4} (8) & +0.8{\scriptsize $\pm$3.8} (7) \\
\quad Uncapped, rubbings & 33.4{\scriptsize $\pm$3.3} & 35.6{\scriptsize $\pm$3.1} & +7.5{\scriptsize $\pm$4.4} (10) & +5.7{\scriptsize $\pm$5.0} (8) & +3.4{\scriptsize $\pm$5.1} (7) & \ensuremath{-}0.7{\scriptsize $\pm$5.9} (5) & +3.5{\scriptsize $\pm$3.6} (8) & +1.4{\scriptsize $\pm$2.9} (6) & \ensuremath{-}2.4{\scriptsize $\pm$5.3} (2) \\
\midrule
\multicolumn{10}{l}{\textit{Name grouping}} \\
\quad All images & 65.8{\scriptsize $\pm$1.7} & 66.3{\scriptsize $\pm$1.7} & +2.1{\scriptsize $\pm$1.3} (9) & +4.4{\scriptsize $\pm$1.2} (10) & +2.0{\scriptsize $\pm$2.0} (8) & +2.1{\scriptsize $\pm$1.3} (9) & +5.0{\scriptsize $\pm$1.5} (10) & +1.1{\scriptsize $\pm$2.1} (7) & +2.4{\scriptsize $\pm$1.0} (10) \\
\quad Rubbings only & 63.5{\scriptsize $\pm$2.4} & 62.3{\scriptsize $\pm$1.7} & +1.9{\scriptsize $\pm$1.3} (9) & +2.8{\scriptsize $\pm$2.3} (8) & +2.3{\scriptsize $\pm$3.5} (8) & \ensuremath{-}0.1{\scriptsize $\pm$1.9} (4) & +3.0{\scriptsize $\pm$1.4} (9) & +2.4{\scriptsize $\pm$2.0} (9) & +0.7{\scriptsize $\pm$1.5} (8) \\
\quad Tracings only & 64.1{\scriptsize $\pm$1.1} & 62.0{\scriptsize $\pm$1.4} & +0.9{\scriptsize $\pm$1.5} (6) & \ensuremath{-}5.2{\scriptsize $\pm$3.6} (2) & \ensuremath{-}3.6{\scriptsize $\pm$3.9} (2) & \ensuremath{-}5.6{\scriptsize $\pm$3.8} (1) & \ensuremath{-}2.9{\scriptsize $\pm$2.2} (0) & \ensuremath{-}1.4{\scriptsize $\pm$2.9} (4) & \ensuremath{-}3.7{\scriptsize $\pm$2.0} (0) \\
\bottomrule
\end{tabular}

%% file: tables/tab_imgsplit.tex
\begin{tabular}{lrrrrrr}
\toprule
 & \multicolumn{3}{c}{Statistics added to CharID} & \multicolumn{3}{c}{DINOv2 added to CharID +} \\
\cmidrule(lr){2-4}\cmidrule(lr){5-7}
Test set & all 8 & geometry & intensity & all 8 & geometry & intensity \\
\midrule
All images & +2.4{\scriptsize $\pm$1.5} (9) & +2.3{\scriptsize $\pm$1.3} (9) & +0.7{\scriptsize $\pm$1.6} (7) & +2.8{\scriptsize $\pm$0.8} (10) & +3.2{\scriptsize $\pm$1.1} (10) & +4.4{\scriptsize $\pm$1.4} (10) \\
Rubbings only & +4.0{\scriptsize $\pm$1.8} (10) & +3.2{\scriptsize $\pm$1.3} (10) & +1.6{\scriptsize $\pm$1.7} (9) & +0.8{\scriptsize $\pm$2.1} (6) & +1.6{\scriptsize $\pm$2.3} (8) & +2.6{\scriptsize $\pm$2.2} (9) \\
Uncapped, rubbings & +7.5{\scriptsize $\pm$4.4} (10) & +5.6{\scriptsize $\pm$3.1} (10) & +2.7{\scriptsize $\pm$2.2} (9) & \ensuremath{-}0.7{\scriptsize $\pm$5.9} (5) & +0.5{\scriptsize $\pm$5.7} (6) & +3.2{\scriptsize $\pm$5.5} (7) \\
\bottomrule
\end{tabular}

%% file: tables/tab_hog.tex
\begin{tabular}{lrrrrrrr}
\toprule
 & \multicolumn{3}{c}{HOG probe} & \multicolumn{3}{c}{HOG added to} & vs.\ DINOv2 \\
\cmidrule(lr){2-4}\cmidrule(lr){5-7}\cmidrule(lr){8-8}
Test set & Vessel & Unseen & $C$ & CharID & CharID+img. & CharID+geom. & +CharID \\
\midrule
All images & 41.2 & 19.6 & $10^{-3}$ & +2.7{\scriptsize $\pm$1.4} (10) & +1.7{\scriptsize $\pm$1.0} (10) & +2.2{\scriptsize $\pm$1.1} (9) & \ensuremath{-}2.7{\scriptsize $\pm$1.9} (0) \\
Rubbings only & 36.9 & 18.6 & $10^{-3}$ & +3.6{\scriptsize $\pm$1.9} (10) & +2.0{\scriptsize $\pm$1.7} (9) & +2.7{\scriptsize $\pm$1.7} (9) & \ensuremath{-}1.0{\scriptsize $\pm$2.7} (4) \\
Tracings only & 47.3 & 19.7 & $10^{-3}$ & +1.1{\scriptsize $\pm$1.2} (7) & +0.5{\scriptsize $\pm$1.2} (7) & +1.3{\scriptsize $\pm$1.7} (9) & +5.0{\scriptsize $\pm$2.2} (10) \\
\bottomrule
\end{tabular}

%% file: tables/tab_grid.tex
\begin{tabular}{lrrrrrrrrrr}
\toprule
 & \multicolumn{4}{c}{DINOv2, 8 periods} & \multicolumn{4}{c}{CLIP, 8 periods} & \multicolumn{2}{c}{4 dyn., vessel} \\
\cmidrule(lr){2-5}\cmidrule(lr){6-9}\cmidrule(lr){10-11}
Configuration & Glyph & Vessel & MAE & Unseen & Glyph & Vessel & MAE & Unseen & DINOv2 & CLIP \\
\midrule
Majority class (vessel) & 19.0 & 38.5 & 1.66 & 5.3 & 19.0 & 38.5 & 1.66 & 5.3 & 45.4 & 45.4 \\
Majority class (glyph) & 23.2 & 24.1 & 1.43 & 12.6 & 23.2 & 24.1 & 1.43 & 12.6 & 45.4 & 45.4 \\
Character identity (CharID) & 48.5 & 60.7 & 0.70 & 12.6 & 48.5 & 60.7 & 0.70 & 12.6 & 78.0 & 78.0 \\
Bag of characters (BoC) & 38.7 & 59.5 & 0.81 & 5.3 & 38.7 & 59.5 & 0.81 & 5.3 & 75.7 & 75.7 \\
Softmax probe & 41.2 & 54.5 & 0.78 & 31.4 & 39.2 & 50.5 & 0.89 & 30.4 & 71.5 & 68.5 \\
Softmax + CharID & 52.7 & 66.8 & 0.54 & 31.4 & 52.8 & 64.3 & 0.54 & 30.4 & 81.9 & 79.3 \\
Softmax + BoC & 53.7 & 64.9 & 0.59 & 36.2 & 54.3 & 62.3 & 0.64 & 33.8 & 79.4 & 78.3 \\
Softmax, shuffled labels & 18.1 & 15.1 & 2.17 & 15.5 & 20.5 & 18.7 & 1.89 & 15.0 & 41.5 & 43.4 \\
Ordinal probe & 42.5 & 54.1 & 0.79 & 32.9 & 39.9 & 51.1 & 0.86 & 35.7 & 71.4 & 67.7 \\
Ordinal + CharID & 53.9 & 66.7 & 0.54 & 32.9 & 53.3 & 64.6 & 0.54 & 35.7 & 81.4 & 78.0 \\
Ordinal, shuffled labels & 19.0 & 13.2 & 2.30 & 13.5 & 21.0 & 13.6 & 2.33 & 17.4 & 41.4 & 43.8 \\
Softmax, char-centred & 26.0 & 32.3 & 1.60 & 25.6 & 25.5 & 29.0 & 1.57 & 21.3 & 48.6 & 44.7 \\
Softmax, char-centred + CharID & 50.5 & 63.2 & 0.65 & 25.6 & 50.8 & 63.5 & 0.60 & 21.3 & 80.6 & 79.8 \\
Ordinal, char-centred & 26.5 & 29.2 & 1.82 & 26.6 & 26.4 & 26.9 & 1.77 & 24.6 & 48.4 & 45.2 \\
Ordinal, char-centred + CharID & 50.4 & 63.4 & 0.62 & 26.6 & 49.9 & 61.9 & 0.65 & 24.6 & 79.9 & 79.9 \\
\bottomrule
\end{tabular}

%% file: tables/tab_bylen.tex
\begin{tabular}{lrrrrrrrrrr}
\toprule
 &  &  & \multicolumn{4}{c}{All images} & \multicolumn{2}{c}{Rub.} & \multicolumn{2}{c}{Trac.} \\
\cmidrule(lr){4-7}\cmidrule(lr){8-9}\cmidrule(lr){10-11}
Glyphs & $n$ & Char. & DINO & DINO$_w$ & CLIP & Img. & DINO & DINO$_w$ & DINO & DINO$_w$ \\
\midrule
1 & 343 & 53.1 & +8.5{\scriptsize (10)} & +8.9{\scriptsize (10)} & +8.5{\scriptsize (10)} & +4.4{\scriptsize (10)} & +6.8{\scriptsize (10)} & +7.1{\scriptsize (10)} & \ensuremath{-}3.2{\scriptsize (1)} & +3.8{\scriptsize (10)} \\
2 & 180 & 65.5 & +5.7{\scriptsize (8)} & +6.3{\scriptsize (10)} & +5.0{\scriptsize (10)} & +1.0{\scriptsize (7)} & +4.3{\scriptsize (7)} & +5.2{\scriptsize (10)} & \ensuremath{-}1.4{\scriptsize (4)} & +3.4{\scriptsize (7)} \\
3--5 & 117 & 67.1 & +2.8{\scriptsize (7)} & +1.9{\scriptsize (7)} & +2.9{\scriptsize (7)} & +1.8{\scriptsize (7)} & +2.2{\scriptsize (6)} & +2.9{\scriptsize (8)} & \ensuremath{-}7.2{\scriptsize (1)} & +3.2{\scriptsize (6)} \\
$\geq$6 & 123 & 73.9 & \ensuremath{-}1.2{\scriptsize (3)} & +1.4{\scriptsize (5)} & +0.1{\scriptsize (6)} & \ensuremath{-}0.5{\scriptsize (4)} & +1.0{\scriptsize (5)} & +2.7{\scriptsize (9)} & \ensuremath{-}11.1{\scriptsize (0)} & +0.2{\scriptsize (4)} \\
\bottomrule
\end{tabular}

%% file: tables/tab_levels.tex
\begin{tabular}{lrll}
\toprule
Pair of glyphs & Chars & DINOv2 & CLIP \\
\midrule
Same vessel & 1108 & 0.703 {\scriptsize [0.695, 0.711]} & 0.386 {\scriptsize [0.382, 0.391]} \\
Same period & 1017 & 0.828 {\scriptsize [0.822, 0.833]} & 0.458 {\scriptsize [0.455, 0.461]} \\
1 period apart & 777 & 0.843 {\scriptsize [0.837, 0.849]} & 0.472 {\scriptsize [0.469, 0.476]} \\
2 periods apart & 497 & 0.863 {\scriptsize [0.856, 0.871]} & 0.483 {\scriptsize [0.478, 0.488]} \\
3 periods apart & 299 & 0.895 {\scriptsize [0.884, 0.905]} & 0.495 {\scriptsize [0.488, 0.502]} \\
\bottomrule
\end{tabular}

%% file: tables/tab_markers.tex
\begin{tabular}{llrrrrrr}
\toprule
Char & Periods & Vessels & $\Delta d$ & $p$ & $q$ & $p_\text{CLIP}$ & $p_\text{rub}$ \\
\midrule
\textbf{\zh{相}} & WZ-E, ZG-E, ZG-L & 16 & 0.121 & \ensuremath{1.0\times10^{-4}} & \textbf{0.03} & \ensuremath{3.0\times10^{-4}} & 0.001 \\
\textbf{\zh{伐}} & Shang, WZ-E & 18 & 0.106 & \ensuremath{1.0\times10^{-4}} & \textbf{0.03} & 0.002 & 0.004 \\
\zh{角} & Shang, WZ-M, WZ-L, ZG-E & 12 & 0.154 & \ensuremath{4.0\times10^{-4}} & 0.07 & 0.005 & 0.009 \\
\zh{隻} & Shang, WZ-E & 17 & 0.096 & \ensuremath{9.0\times10^{-4}} & 0.11 & 0.001 & 0.02 \\
\zh{買} & Shang, WZ-E, CQ-L & 12 & 0.135 & 0.001 & 0.11 & 0.09 & 0.20 \\
\zh{保} & Shang, WZ-E & 17 & 0.054 & 0.002 & 0.15 & 0.002 & 0.73 \\
\zh{咸} & Shang, WZ-E & 18 & 0.137 & 0.002 & 0.15 & 0.02 & 0.04 \\
\zh{左} & Shang, WZ-E, WZ-M & 16 & 0.085 & 0.002 & 0.15 & 0.02 & 0.15 \\
\zh{虎} & Shang, WZ-E, WZ-M & 16 & 0.152 & 0.003 & 0.17 & \ensuremath{8.0\times10^{-4}} & 0.03 \\
\zh{東} & Shang, WZ-E & 15 & 0.128 & 0.004 & 0.19 & \ensuremath{8.0\times10^{-4}} & 0.06 \\
\bottomrule
\end{tabular}